\documentclass[10pt,twocolumn,letterpaper]{article}
\usepackage[pagenumbers]{cvpr}
\usepackage{colortbl}
\definecolor{pretrainblue}{RGB}{35,103,169}
\definecolor{pretrainred}{RGB}{184,58,58}
\newcommand{\pretrainyes}{\textcolor{pretrainblue}{\ensuremath{\checkmark}}}
\newcommand{\pretrainno}{\textcolor{pretrainred}{\ensuremath{\times}}}
\definecolor{heatParam}{RGB}{200,215,225}
\definecolor{heat1}{RGB}{196,221,238}
\definecolor{heat2}{RGB}{204,225,200}
\definecolor{heat3}{RGB}{244,223,198}
\definecolor{heat4}{RGB}{200,221,230}
\definecolor{heat5}{RGB}{209,227,207}
\definecolor{heat6}{RGB}{242,230,200}
\definecolor{heat7}{RGB}{222,211,231}
\definecolor{heat8}{RGB}{213,227,198}
\definecolor{heat9}{RGB}{239,215,211}
\definecolor{heat10}{RGB}{198,225,215}
\definecolor{heat11}{RGB}{202,217,234}
\definecolor{heat12}{RGB}{225,228,200}

\usepackage{placeins}
\usepackage{cuted}
\definecolor{cvprblue}{rgb}{0.21,0.49,0.74}
\usepackage[pagebackref,breaklinks,colorlinks,allcolors=cvprblue]{hyperref}
\title{BiWAM: A Lightweight Bimanual World-Action Model with \\ Causal Interaction Modeling}
\author{
Hongming Fu$^{1,2\ast}$ \quad Yuqi Yang$^{2\ast}$ \quad Zhimu Zhou$^{1,2}$ \quad Junsen Zhang$^{3,2}$ \\
Yixin Lin$^{1,2}$ \quad Binhua Zuo$^{2\dagger}$ \quad Bo Zhao$^{1\dagger}$ \\
{\small $^{1}$School of AI, Shanghai Jiao Tong University \quad $^{2}$Quicrobot \quad $^{3}$Zhejiang University} \\[3pt]
{\small $^{\ast}$Equal contribution \quad $^{\dagger}$Corresponding authors} \\
{\tt\small \{fuhongming, bo.zhao\}@sjtu.edu.cn} \\
{\tt\small \href{https://frank-f2022.github.io/projects/BiWAM/}{\textcolor{magenta}{frank-f2022.github.io/projects/BiWAM}}}
}
\begin{document}
\maketitle
\begin{abstract}
Bimanual manipulation requires each arm to adapt to scene changes caused by the actions of both arms.
World-action models anticipate scene evolution, but scene-level supervision leaves each arm's interaction implicit, while terminal forecasting lacks direct supervision of the intermediate states relevant to later movements.
We therefore introduce BiWAM, a lightweight bimanual world-action model that learns arm-specific visual states and models their evolution under joint actions through causal interaction modeling.
The model integrates three designs: (i) bimanual state learning, which aligns current and future states with a consistent description of each arm's interaction while preserving shared scene information; (ii) action-conditioned consequence prediction, which forecasts each arm's intermediate future state from the preceding candidate actions of both arms; and (iii) causal consequence-action interaction, which organizes joint actions and predicted consequences along a shared timeline, exposing each consequence only to subsequent action positions.
Predictive states and coordinated actions are learned jointly.
On RoboTwin 2.0, BiWAM (0.44B) achieves 71.18\% and 49.30\% success under clean and randomized conditions with clean-only training, surpassing $\pi_{0.5}$ at about 13\% of its parameter count.
BiWAM-L (0.84B) further improves success to 75.36\% and 62.74\% under the two conditions, respectively.
\end{abstract}

\section{Introduction}
\label{sec:intro}

\begin{figure}[t]
  \centering
  \includegraphics[page=1,width=\columnwidth]{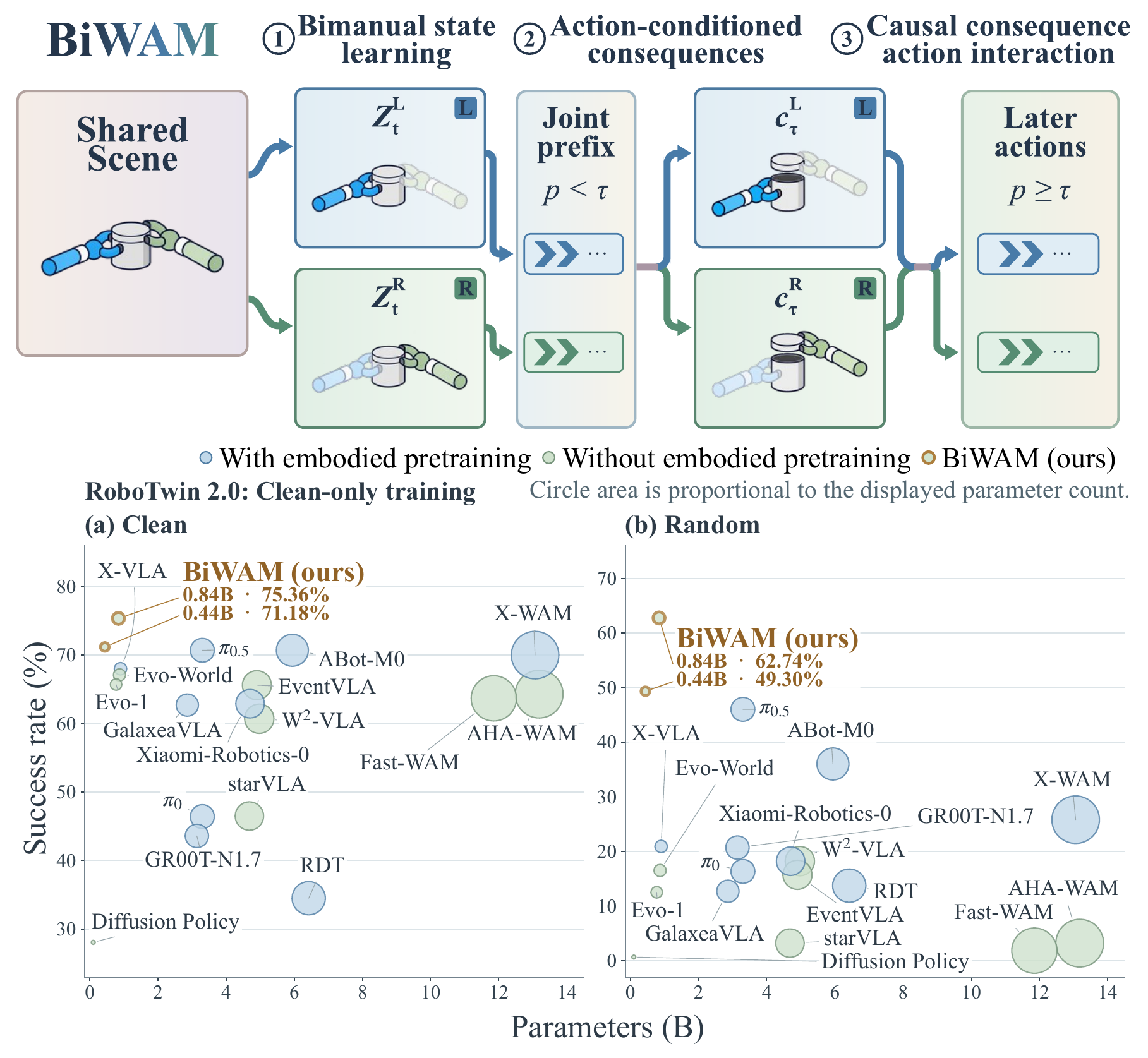}
  \caption{\textbf{BiWAM at a glance.} Top: From a shared scene, the model learns arm-associated states (blue: left; green: right) and predicts their intermediate consequences from a joint action prefix. A causal interface makes each consequence available to subsequent action positions, linking the two arms along a shared timeline. Bottom: RoboTwin 2.0 clean-only results and parameter counts from \cref{tab:robotwin-clean}.}
  \label{fig:overview}
\end{figure}

Bimanual manipulation allows robots to complete tasks that require complementary actions, such as stabilizing a container while opening it or repositioning an object for the other arm's next operation~\cite{voxact,bipremanip}.
These tasks couple two interactions with a shared environment: each arm needs information about its own operation, while either arm can change the conditions under which the other acts.
Visual imitation policies learn coordinated action sequences from demonstrations~\cite{act,diffusionpolicy,rdt,flower}.
World-action modeling additionally learns how the scene evolves with action execution~\cite{gr1,dreamzero,flare}, offering a route from perception to coordinated control.
The central question is not only what the future looks like, but which part of it each arm should track and when that prediction should enter action generation.

Bimanual policies organize arm-specific observations and shared computations~\cite{interact,anybimanual,twinvla}.
World-action models predict future observations in different forms, including images or video~\cite{videovla}, visual features such as DINO and V-JEPA representations~\cite{dinowm,vjepapolicy}, and geometric or motion representations such as depth features, optical flow, and point trajectories~\cite{dreamwam,evodepth,evoworld}.
When prediction is formulated as a scene-level target, the association between an anticipated change and the arm that will act on it remains implicit.
The two interactions are also coupled: the future state relevant to one arm can depend on the actions of the other.
Existing predictive interfaces expose future information in different ways, including auxiliary supervision, internal future tokens, joint generation, and proposal scoring~\cite{flare,gap,cosmospolicy,fact}.
These designs establish that future prediction can inform control.
A further question is how to associate intermediate consequences with each arm and connect them to preceding joint actions and subsequent movements.
This question determines both the content of the predicted state and the point at which action generation can use it.

We therefore introduce \textbf{BiWAM}, a unified world-action model for bimanual manipulation.
Built on shared visual-language perception and an action expert, the model realizes causal interaction modeling through three designs.
\cref{fig:overview} summarizes its overall organization.
\textbf{(i) Bimanual state learning.}
Arm-specific visual states are derived from a shared scene representation, allowing each arm to retain information about the common environment.
To ground these states in their respective interactions, we construct arm-associated visual targets from each arm's workspace in the head view and its corresponding wrist view.
A consistent target description is maintained across the present and future, linking current-state learning with the prediction of action consequences.
\textbf{(ii) Action-conditioned consequence prediction.}
The future interaction state of either arm is predicted as a consequence of both arms' preceding candidate actions.
Because the shared expert couples this prediction with action generation, each consequence follows the joint action chunk as it is refined.
\textbf{(iii) Causal consequence-action interaction.}
Each consequence is computed from the joint action prefix that precedes it.
Its representation becomes available only to subsequent action positions, so the expert can use a predicted outcome when it becomes relevant.
The model jointly learns interaction states, action consequences, and the bimanual policy.

With clean-only training, BiWAM (0.44B) achieves 71.18\% clean and 49.30\% randomized success on RoboTwin 2.0, surpassing $\pi_{0.5}$ (70.70\% and 46.00\%) at about 13\% of its size.
BiWAM-L (0.84B), with a larger backbone and higher resolution, further improves success to 75.36\% and 62.74\%.

Our contributions are threefold:
\begin{itemize}
    \item We present BiWAM, a unified world-action model that learns arm-specific interaction states from a shared scene and integrates representations of joint action consequences into bimanual action generation.
    \item We formulate bimanual prediction and control with arm-associated states that link current perception and future consequences, causally connecting preceding joint actions to subsequent movements within a \mbox{shared action expert}.
    \item Extensive experiments on bimanual manipulation benchmarks and real-world tasks demonstrate that BiWAM achieves strong manipulation performance and generalization with a lightweight model.
\end{itemize}

\section{Related work}
\label{sec:related}

\paragraph{Bimanual visuomotor control.}
Action chunking and diffusion policies learn temporally extended movements from demonstrations~\cite{act,diffusionpolicy}.
Large-scale pretraining extends their task and embodiment coverage~\cite{rdt,flower}.
Bimanual methods organize the relation between the arms through hierarchical attention~\cite{interact}, arm-specific visual alignment~\cite{anybimanual}, or shared perception and action components~\cite{twinvla}.
Other designs assign spatial roles and prepare subsequent operations~\cite{voxact,bipremanip}, compose unimanual policies~\cite{energyaction}, or structure paired action features and perception--control representations~\cite{biroad,cubic}.
Together, these methods show the importance of sharing information and coordinating action across arms.
This motivates a complementary question: how should visual states reflect the interaction of each arm while retaining the shared scene context on which coordination depends?
BiWAM addresses this question through arm-associated states and their evolution under the actions of both arms.

\paragraph{Visual states for manipulation.}
Predictive learning depends on the target that a policy is asked to anticipate.
DINO-WM learns dynamics in pretrained visual features~\cite{dinowm}, and implicit depth enriches spatial state~\cite{evodepth}.
Other methods emphasize dynamic regions, semantic alignment, affordances, complementary visual projections, or motion~\cite{dreamvla,agra,affordancewam,cfwam,dreamwam,evoworld}.
Other approaches investigate complementary spatial targets, multi-view observations, or predictive geometry~\cite{futureduet,egowam,cpr}.
These studies show that the choice of predictive content and representation can shape action learning.
For bimanual manipulation, this choice also raises a question of how the predicted state relates to each arm's interaction within a shared scene.
BiWAM uses a consistent arm-associated visual description to supervise both the current state and future consequences, while allowing each online state to read the complete scene.

\paragraph{Predictive interfaces in world-action modeling.}
World-action models learn scene evolution together with action generation~\cite{gr1,videovla,dreamzero,motus,lingbotva}.
Their predictive objectives can shape representations for action learning, while their predicted states may also serve as inputs to action generation.
For example, Imaginative Coordination and FutureDuet use future prediction as supervision~\cite{imaginative,futureduet}; Fast-WAM co-trains video and action experts with shared attention, but skips future video prediction at inference~\cite{fastwam}.
FLARE aligns future-token representations with observation features at the action horizon and retains their interaction with candidate actions in the action expert at inference~\cite{flare}.
These examples connect prediction and policy learning in different ways, motivating a closer look at the interface available to the policy at inference.

\begin{figure}[t]
  \centering
  \includegraphics[page=2,width=\columnwidth]{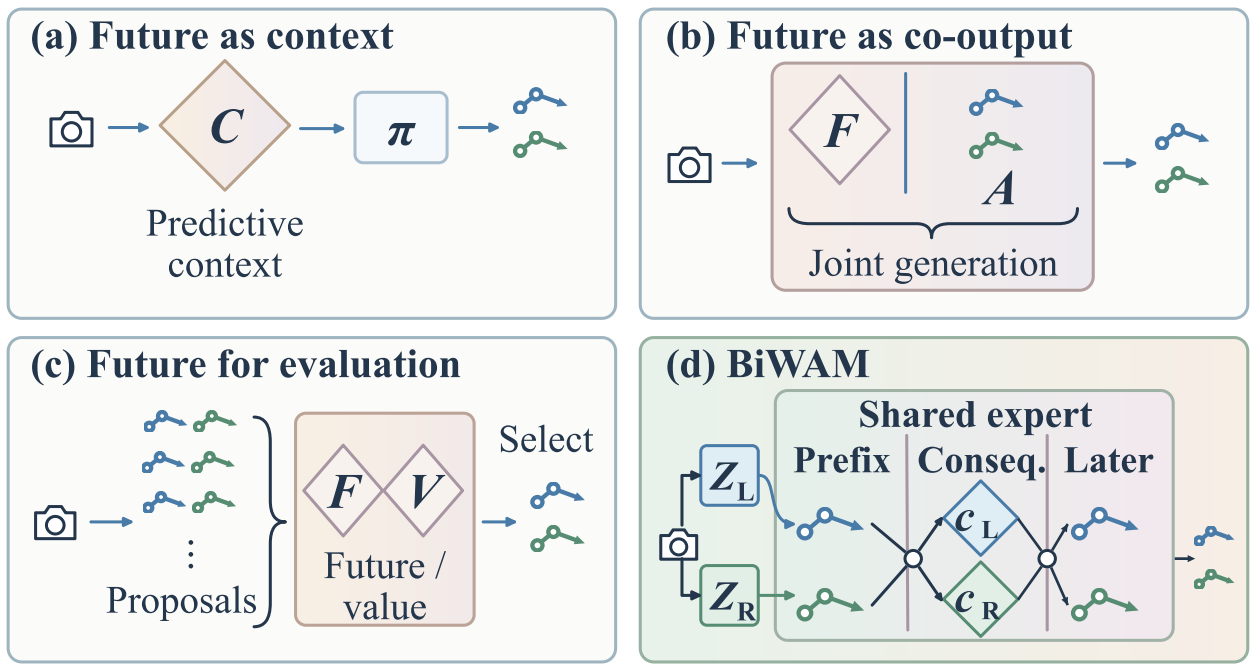}
  \caption{\textbf{Roles of prediction in action generation.} Future representations can serve as (a) policy context, (b) a jointly generated output, or (c) a means to evaluate action proposals. (d) BiWAM conditions arm-associated consequences on a joint action prefix and exposes them to later actions.}
  \label{fig:interfaces}
\end{figure}

As illustrated in \cref{fig:interfaces}, predictive representations can condition action generation, as in ForeWAM~\cite{forewam}; future states and actions can be generated jointly~\cite{gap,cosmospolicy}; or predicted outcomes can help evaluate candidate actions~\cite{fact,cosmospolicy}.
Latent subgoals offer another connection between future states and actions~\cite{lawam}.
These roles are complementary rather than mutually exclusive: a method may combine them or support different inference modes.

As shown in \cref{fig:interfaces}(d), BiWAM organizes arm-associated current states and consequences at multiple future offsets along a shared causal timeline for bimanual manipulation.
As the joint action chunk is refined, the shared expert recomputes consequence representations with access to both arms' preceding candidate actions, while a causal mask makes intermediate consequences available to \mbox{subsequent action positions}.

\section{Method}
\label{sec:method}

\subsection{Overview}

\begin{figure*}[t]
  \centering
  \includegraphics[page=3,width=\textwidth]{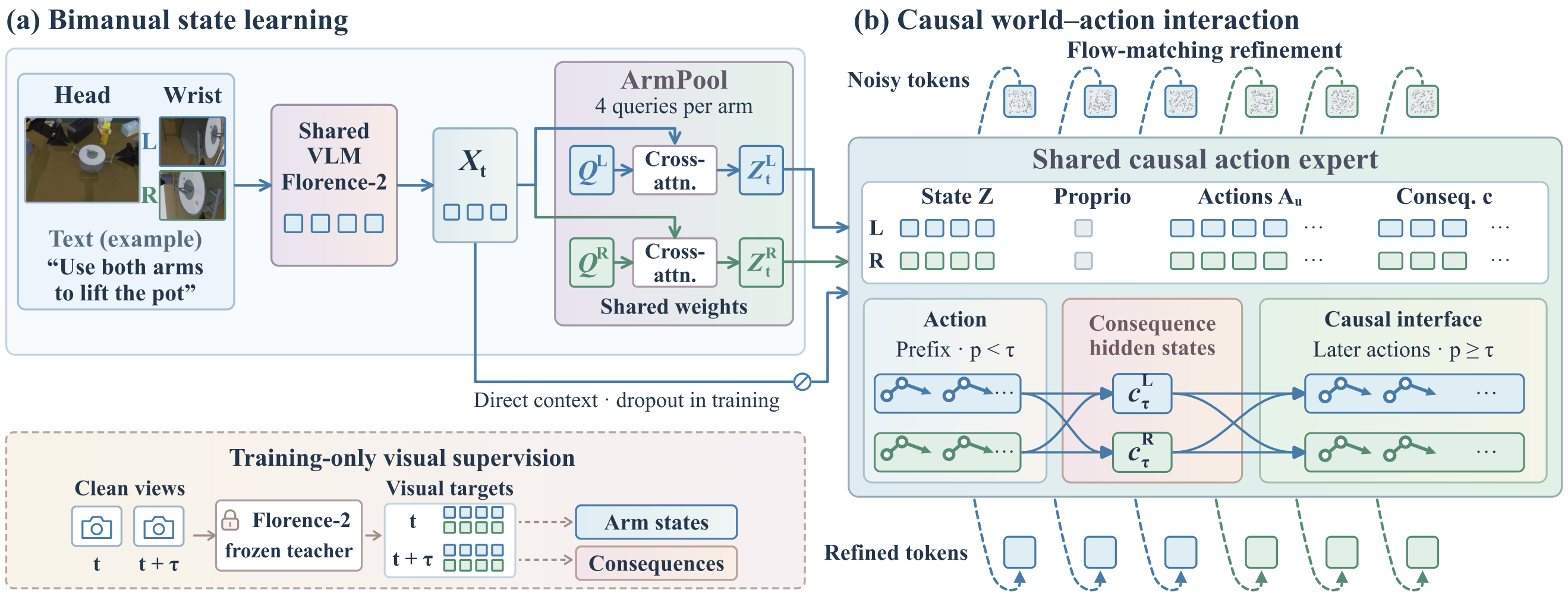}
  \caption{\textbf{BiWAM architecture.} (a) Arm-specific queries extract states from shared visual-language features; clean head-region and wrist features supervise the states and their future consequences. (b) A shared action expert combines both arms' states, candidate actions, and consequence queries. Its causal interface links the joint action prefix to intermediate consequences and exposes these representations to later actions during flow refinement.}
  \label{fig:method}
\end{figure*}

Given head and wrist images $o_t$, a language instruction $\ell$, and proprioception $s_t$, BiWAM predicts a synchronized bimanual action chunk $A_t=\{a_{t+p}^{\mathrm{L}},a_{t+p}^{\mathrm{R}}\}_{p=0}^{H-1}$, where $H$ is the action horizon.
As shown in \cref{fig:method}, a shared Florence-2 encoder~\cite{florence} produces a visual-language representation $X_t$, from which arm-specific queries extract two interaction states.
A shared action expert combines these states with proprioception, candidate actions, and consequence queries; it also reads $X_t$ directly.
We refer to this organization as causal interaction modeling: the expert predicts arm-associated consequences from the preceding joint actions, and a causal attention mask makes those consequences available to subsequent action positions along the shared timeline.
The expert recomputes these consequences as flow matching refines the action chunk.

\subsection{Bimanual state learning}
\label{sec:state}

\paragraph{Arm-associated state representations.}
Coordinating two arms requires a state that preserves each arm's interaction while retaining information about the shared scene.
As shown in \cref{fig:method}(a), we use arm-specific learned queries to extract such states from $X_t$:
\begin{equation}
    Z_t^a=P_\theta(Q^a,X_t), \qquad
    a\in\{\mathrm{L},\mathrm{R}\}.
    \label{eq:state}
\end{equation}
Here $Q^a$ denotes the queries for arm $a$, and the query-based aggregation network $P_\theta$ (ArmPool) is shared across arms.
Each arm can attend to the full visual-language representation; the queries and supervision distinguish the interaction represented by its state.
This distinction is important when an interaction spans both sides of the scene: the two summaries can use common objects and the other arm as context, while retaining separate representations for their own subsequent actions.
The resulting state tokens are passed to the action expert, so the representation trained by visual supervision is also available to the policy.

\paragraph{Consistent supervision across time.}
To associate each state with its arm, we construct a visual target from the arm's work region in the head view and its own wrist view.
A frozen visual encoder extracts these features from unaugmented frames at the current time and future offsets $\tau\in\mathcal{T}\subseteq\{1,\ldots,H\}$:
\begin{equation}
    y_{t+\tau}^a
    =\bigl[
       \phi_{\mathrm{h}}(o_{t+\tau};r_t^a),\
       \phi_{\mathrm{w}}^a(o_{t+\tau})
      \bigr], \qquad \tau\in\{0\}\cup\mathcal{T}.
    \label{eq:target}
\end{equation}
The frozen teacher is the Florence-2 visual encoder. The region $r_t^a$ is obtained by projecting the arm's demonstrated end-effector path over the full action chunk into the head camera.
The operators $\phi_{\mathrm{h}}$ and $\phi_{\mathrm{w}}^a$ summarize the frozen features in that region and the corresponding wrist view, respectively.
For the head view, the encoder's features are pooled onto a spatial grid, then aggregated using the overlap with $r_t^a$; the wrist features are averaged over the corresponding view.
We reuse the same region at every offset to provide consistent arm-associated supervision; the expert's temporal mask controls the action information available to each consequence.
Without work-region boxes, the head target is pooled over the full view. These demonstration-derived regions supervise training and are not required at inference.

A current-state prediction head $g_s$ produces $\hat y_t^a=g_s(M^{-1}\sum_{m=1}^{M}Z_{t,m}^a)$, where $M$ is the number of state tokens per arm.
It is trained to match $y_t^a$, whereas future targets supervise the consequence states introduced below.
The head is applied to the visual state rather than to proprioception, which is provided to the expert separately.

The state prediction head predicts features of unaugmented frames from augmented observations.
To encourage the expert to use the arm states alongside its direct access to $X_t$, we replace the direct context with a learned null context for $30\%$ of training examples.
The arm states are computed from the online context before context dropout and remain visible to the expert.
Both action learning and current-state supervision update the state encoder, linking the learned summaries to control \mbox{as well as visual prediction}.
\subsection{Action-conditioned consequence prediction}
\label{sec:consequence}

An arm's future interaction can depend on the movements of both arms.
We therefore predict consequences from the joint candidate action chunk rather than treating each arm's future independently.
As shown in \cref{fig:method}(b), at flow time $u$ the shared expert receives the current states, proprioception, candidate actions $A_u$, and learned consequence queries for both arms.
For each arm, the input sequence contains its state tokens, a proprioception token, its candidate action tokens, and consequence queries at the selected offsets.
The two arm sequences are concatenated and processed by the same expert; arm-specific input projections and embeddings preserve their identities while the attention mask determines how they exchange information.

For a horizon of $H=50$, we use consequence offsets $\mathcal{T}=\{10,20,30,40,50\}$.
The consequence query at offset $\tau$ is a learned input token associated with arm $a$.
Its final hidden state $c_\tau^a$ forms an arm-associated predictive representation at offset $\tau$, with access to the preceding candidate actions of both arms.
Without a future image as input, the query reads the arm states, proprioception, visible action prefix, and visual-language context through the expert.

A shared, training-only consequence prediction head maps the final hidden state $c_\tau^a$ to a feature prediction supervised by $y_{t+\tau}^a$.
The same head is used across arms and offsets, while the target maintains the arm association defined for the current state.
Within the expert blocks, later action positions can attend to the hidden representations of consequence tokens under the visibility rule below.
As flow matching refines $A_u$, the expert recomputes the consequence states from the updated candidate actions at each step.
Consequently, the future representation is tied to the current candidate rather than fixed \mbox{before action generation}.
\begin{figure}[t]
  \centering
  \includegraphics[page=4,width=\columnwidth]{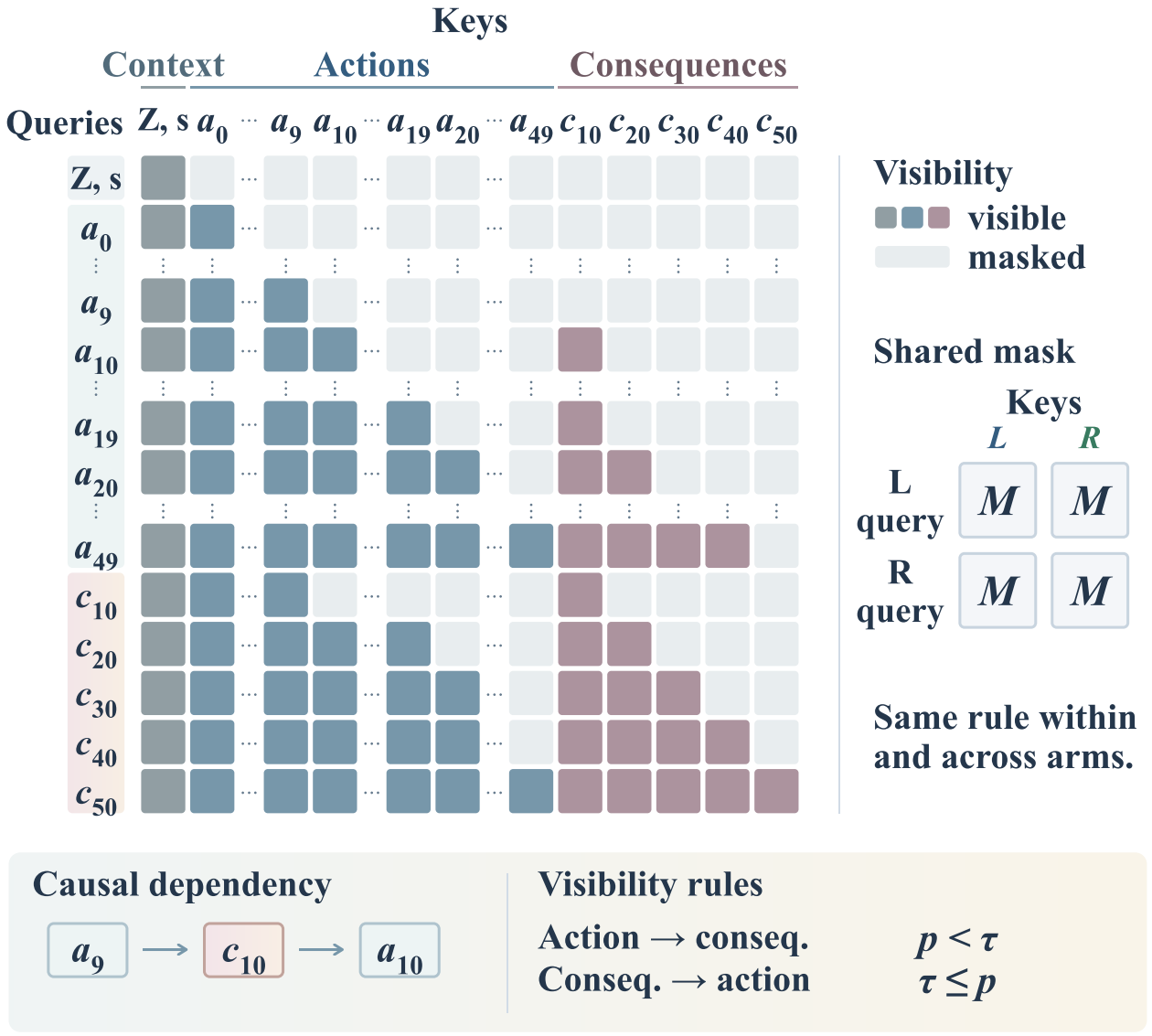}
  \caption{\textbf{Causal self-attention mask.} Rows denote queries and columns denote keys; colored cells are visible and pale cells are masked. Each consequence $c_\tau$ reads actions $a_p$ with $p<\tau$, while actions read consequences with $\tau\leq p$. The same mask applies within and across arms.}
  \label{fig:mask}
\end{figure}

\subsection{Causal consequence-action interaction}
\label{sec:causal}

A consequence at offset $\tau$ describes the interaction after the first $\tau$ actions, and is relevant to the actions that follow.
We express this temporal relation through the expert's self-attention mask, as shown in \cref{fig:mask}.
For either query arm $a$ and key arm $b$, the visibility between action and consequence positions satisfies
\begin{equation}
\begin{aligned}
    c_\tau^a \text{ reads } a_{t+p}^b
       &\quad \text{if }p<\tau,\\
    a_{t+p}^a \text{ reads } c_\tau^b
       &\quad \text{if }\tau\leq p.
\end{aligned}
\label{eq:visibility}
\end{equation}
Here $a_{t+p}^b$ is the corresponding token of candidate $A_u$. Both arms follow the same rule: consequences read preceding joint actions and are available to subsequent actions.
At the same action index, the left- and right-arm tokens can attend to each other, but neither can read actions at later indices.
For example, $c_{10}^a$ can attend to the first ten actions of each arm, and action positions from $a_{t+10}$ onward can attend to that consequence.
Current states and proprioception are restricted to current information, and consequence positions can also read consequences at the same or earlier offsets.
The terminal consequence at $\tau=H$ receives future-feature supervision but has no later action position to condition within the same chunk.
Thus, the mask organizes predictions and actions along one shared timeline without requiring them to be generated in separate stages.
Here causal denotes temporal precedence \mbox{within the action chunk}.

This interaction links the two types of state: $Z_t^a$ summarizes the current observation, while $c_\tau^a$ represents its predicted evolution under candidate actions.
During training, the consequence prediction head provides feature supervision, while intermediate consequence representations give later action positions access to this information.
\subsection{Learning and inference}
\label{sec:learning}

We jointly train action generation and the two predictive representations:
\begin{equation}
    \mathcal{L}
    =\mathcal{L}_{\mathrm{flow}}
     +\lambda_s\mathcal{L}_{\mathrm{state}}
     +\lambda_c\mathcal{L}_{\mathrm{cons}}.
    \label{eq:objective}
\end{equation}
Flow matching constructs a candidate $A_u=(1-u)A_t+u\epsilon$ from a demonstrated chunk $A_t$ and Gaussian noise $\epsilon$.
The expert predicts its velocity, supervised by the target $\epsilon-A_t$ through $\mathcal{L}_{\mathrm{flow}}$.
Here $u$ denotes the flow noise level and is distinct from the physical time $t$.

$\mathcal{L}_{\mathrm{state}}$ minimizes the feature error between each current-state prediction and $y_t^a$.
$\mathcal{L}_{\mathrm{cons}}$ compares the consequence prediction $g_c(c_\tau^a)$ with $y_{t+\tau}^a$, averaging over arms and future offsets.
Both predictive losses regress frozen visual features extracted from demonstration frames. The consequence loss gives greater weight to less noisy action candidates, which are closer to the demonstrated actions paired with these targets.
The coefficients $\lambda_s$ and $\lambda_c$ \mbox{balance these objectives}.

At inference, the visual-language context and arm states are encoded once, and the expert refines a joint action chunk from noise.
At each refinement step, the expert jointly processes action and consequence tokens under the temporal mask, predicting velocities for the entire bimanual action chunk.
The same learned consequence queries are used at each step, and their hidden states are recomputed from that candidate, allowing later action positions to read an updated representation as the chunk evolves.
The frozen teacher and feature prediction heads are used only during training; inference retains the consequence hidden states inside the expert but does not require future images.
Full target construction, expert inputs, and objective definitions are given in \mbox{the supplementary material}.

\section{Experiments}
\label{sec:experiments}

\subsection{Evaluation setup}
\label{sec:experimental_setup}

We evaluate BiWAM on bimanual manipulation in RoboTwin 2.0~\cite{robotwin2} and RoboDojo~\cite{robodojo}, and on a single-arm adaptation in LIBERO-Plus~\cite{liberoplus}.
RoboTwin contains 50 tasks evaluated under clean and randomized conditions, with 100 trials per task and condition.
Both BiWAM and BiWAM-L are trained on 2,500 clean demonstrations, with 50 demonstrations per task.
For the clean-only BiWAM run on RoboTwin, the policy executes each predicted 50-step action chunk before replanning, unless the episode terminates earlier. The corresponding action positions after the first ten steps can therefore attend to intermediate consequence representations within the same chunk.
LIBERO-Plus evaluates 40 tasks under seven perturbation types.
The Pretrain column summarizes additional model-specific pretraining; initialization details are provided in the supplement.
Further training and evaluation details are provided in the supplementary material.

\subsection{Main results}
\label{sec:quantitative}

\paragraph{Bimanual manipulation on RoboTwin.}
As shown in \cref{tab:robotwin-clean} and \cref{fig:overview}, BiWAM surpasses the listed baselines under both clean and randomized conditions while using approximately 13.3\% of the parameters of $\pi_{0.5}$.
Its strong randomized-scene performance after clean-only training shows effective transfer to scene variation, highlighting the generalization capability of the proposed approach.
BiWAM-L replaces Florence-2-base with Florence-2-large and increases the input resolution from $224\times224$ to $384\times384$, achieving further gains in both settings, especially under randomization, with approximately 25.5\% of the reported parameters of $\pi_{0.5}$.
\mbox{RoboTwin rollouts are provided in the supplement}.

\begin{table}[t]
  \begingroup
\centering
\captionof{table}{\textbf{RoboTwin 2.0: clean-only training.} Success rates (\%) on 50 tasks; bold/underline denote best/second-best.}
\label{tab:robotwin-clean}
\footnotesize
\renewcommand{\arraystretch}{1.08}
\setlength{\aboverulesep}{1.5pt}
\setlength{\belowrulesep}{1.5pt}
\setlength{\tabcolsep}{0.9pt}
\begin{tabular}{@{}lcrrrr@{}}
\toprule
Method & Pretrain & Params (B) & Clean $\uparrow$ & Random $\uparrow$ & Average $\uparrow$ \\
\midrule
Diffusion Policy~\cite{diffusionpolicy} & \pretrainno & \cellcolor{heatParam!100.00!white}\textbf{0.10} & \cellcolor{heat1!0.00!white}28.06 & \cellcolor{heat2!0.00!white}0.64 & \cellcolor{heat3!0.00!white}14.35 \\
RDT~\cite{rdt} & \pretrainyes & \cellcolor{heatParam!51.68!white}6.42 & \cellcolor{heat1!13.62!white}34.50 & \cellcolor{heat2!21.06!white}13.72 & \cellcolor{heat3!17.84!white}24.11 \\
$\pi_0$~\cite{black2024pi_0} & \pretrainyes & \cellcolor{heatParam!75.54!white}3.30 & \cellcolor{heat1!38.82!white}46.42 & \cellcolor{heat2!25.28!white}16.34 & \cellcolor{heat3!31.13!white}31.38 \\
$\pi_{0.5}$~\cite{intelligence2025pi_} & \pretrainyes & \cellcolor{heatParam!75.54!white}3.30 & \cellcolor{heat1!90.15!white}70.70 & \cellcolor{heat2!73.04!white}46.00 & \cellcolor{heat3!80.44!white}58.35 \\
GalaxeaVLA~\cite{jiang2026galaxy} & \pretrainyes & \cellcolor{heatParam!78.90!white}2.86 & \cellcolor{heat1!73.23!white}62.70 & \cellcolor{heat2!19.42!white}12.70 & \cellcolor{heat3!42.69!white}37.70 \\
X-VLA~\cite{zheng2026x} & \pretrainyes & \cellcolor{heatParam!93.88!white}0.90 & \cellcolor{heat1!84.44!white}68.00 & \cellcolor{heat2!32.62!white}20.90 & \cellcolor{heat3!55.03!white}44.45 \\
Evo-1~\cite{evoone} & \pretrainno & \cellcolor{heatParam!94.88!white}0.77 & \cellcolor{heat1!79.58!white}65.70 & \cellcolor{heat2!19.10!white}12.50 & \cellcolor{heat3!45.25!white}39.10 \\
ABot-M0~\cite{yang2026abot} & \pretrainyes & \cellcolor{heatParam!55.35!white}5.94 & \cellcolor{heat1!90.15!white}70.70 & \cellcolor{heat2!56.94!white}36.00 & \cellcolor{heat3!71.30!white}53.35 \\
Xiaomi-Robotics-0~\cite{cai2026xiaomi} & \pretrainyes & \cellcolor{heatParam!64.83!white}4.70 & \cellcolor{heat1!73.66!white}62.90 & \cellcolor{heat2!28.28!white}18.20 & \cellcolor{heat3!47.90!white}40.55 \\
Fast-WAM~\cite{fastwam} & \pretrainno & \cellcolor{heatParam!10.17!white}11.85 & \cellcolor{heat1!75.31!white}63.68 & \cellcolor{heat2!1.90!white}1.82 & \cellcolor{heat3!33.64!white}32.75 \\
starVLA~\cite{community2026starvla} & \pretrainno & \cellcolor{heatParam!64.98!white}4.68 & \cellcolor{heat1!38.99!white}46.50 & \cellcolor{heat2!4.12!white}3.20 & \cellcolor{heat3!19.20!white}24.85 \\
GR00T-N1.7~\cite{bjorck2025gr00t} & \pretrainyes & \cellcolor{heatParam!76.76!white}3.14 & \cellcolor{heat1!32.85!white}43.60 & \cellcolor{heat2!32.30!white}20.70 & \cellcolor{heat3!32.54!white}32.15 \\
X-WAM~\cite{xwam} & \pretrainyes & \cellcolor{heatParam!0.92!white}13.06 & \cellcolor{heat1!88.67!white}70.00 & \cellcolor{heat2!40.52!white}25.80 & \cellcolor{heat3!61.33!white}47.90 \\
AHA-WAM~\cite{cai2026aha} & \pretrainno & \cellcolor{heatParam!0.00!white}13.18 & \cellcolor{heat1!76.62!white}64.30 & \cellcolor{heat2!4.12!white}3.20 & \cellcolor{heat3!35.47!white}33.75 \\
EventVLA~\cite{yang2026eventvla} & \pretrainno & \cellcolor{heatParam!63.30!white}4.90 & \cellcolor{heat1!79.37!white}65.60 & \cellcolor{heat2!24.25!white}15.70 & \cellcolor{heat3!48.08!white}40.65 \\
W$^2$-VLA~\cite{w2vla} & \pretrainno & \cellcolor{heatParam!62.77!white}4.97 & \cellcolor{heat1!69.03!white}60.71 & \cellcolor{heat2!28.29!white}18.21 & \cellcolor{heat3!45.90!white}39.46 \\
Evo-World~\cite{evoworld} & \pretrainno & \cellcolor{heatParam!94.11!white}0.87 & \cellcolor{heat1!82.54!white}67.10 & \cellcolor{heat2!25.54!white}16.50 & \cellcolor{heat3!50.18!white}41.80 \\
\midrule
\rowcolor{black!4}\textbf{BiWAM} & \pretrainno & \cellcolor{heatParam!97.40!white}\underline{0.44} & \cellcolor{heat1!91.16!white}\underline{71.18} & \cellcolor{heat2!78.36!white}\underline{49.30} & \cellcolor{heat3!83.89!white}\underline{60.24} \\
\rowcolor{black!4}\textbf{BiWAM-L} & \pretrainno & \cellcolor{heatParam!94.34!white}0.84 & \cellcolor{heat1!100.00!white}\textbf{75.36} & \cellcolor{heat2!100.00!white}\textbf{62.74} & \cellcolor{heat3!100.00!white}\textbf{69.05} \\
\bottomrule
\end{tabular}
\par
\endgroup

\end{table}

\begin{table}[t]
  \begingroup
\centering
\captionof{table}{\textbf{RoboDojo.} Average task-progress score and success rate (\%) across five capabilities.}
\label{tab:robodojo-summary}
\small
\renewcommand{\arraystretch}{1.08}
\setlength{\aboverulesep}{1.5pt}
\setlength{\belowrulesep}{1.5pt}
\setlength{\tabcolsep}{2pt}
\begin{tabular}{@{}lcrrr@{}}
\toprule
Method & Pretrain & Params (B) & Score & SR (\%) \\
\midrule
MolmoAct2~\cite{fang2026molmoact2} & \pretrainyes & \cellcolor{heatParam!63.81!white}5.05 & \cellcolor{heat11!0.00!white}1.02 & \cellcolor{heat12!0.00!white}0.38  \\
LDA-1B~\cite{lyu2026lda} & \pretrainyes & \cellcolor{heatParam!61.30!white}5.37 & \cellcolor{heat11!8.10!white}1.58 & \cellcolor{heat12!3.25!white}0.51  \\
SmolVLA (single-task)~\cite{shukor2025smolvla} & \pretrainyes & \cellcolor{heatParam!99.92!white}\underline{0.45} & \cellcolor{heat11!11.72!white}1.83 & \cellcolor{heat12!11.75!white}0.85  \\
InternVLA-A1~\cite{internvla_a1} & \pretrainyes & \cellcolor{heatParam!79.04!white}3.11 & \cellcolor{heat11!21.13!white}2.48 & \cellcolor{heat12!17.50!white}1.08  \\
GR00T-N1.7~\cite{bjorck2025gr00t} & \pretrainyes & \cellcolor{heatParam!78.81!white}3.14 & \cellcolor{heat11!26.48!white}2.85 & \cellcolor{heat12!23.25!white}1.31  \\
Fast-WAM~\cite{fastwam} & \pretrainno & \cellcolor{heatParam!10.44!white}11.85 & \cellcolor{heat11!35.60!white}3.48 & \cellcolor{heat12!41.25!white}2.03  \\
$\pi_0$~\cite{black2024pi_0} & \pretrainyes & \cellcolor{heatParam!77.55!white}3.30 & \cellcolor{heat11!35.60!white}3.48 & \cellcolor{heat12!28.75!white}1.53  \\
ABot-M0~\cite{yang2026abot} & \pretrainyes & \cellcolor{heatParam!56.83!white}5.94 & \cellcolor{heat11!38.35!white}3.67 & \cellcolor{heat12!33.75!white}1.73  \\
AHA-WAM~\cite{cai2026aha} & \pretrainno & \cellcolor{heatParam!0.00!white}13.18 & \cellcolor{heat11!54.99!white}4.82 & \cellcolor{heat12!50.25!white}2.39  \\
EventVLA~\cite{yang2026eventvla} & \pretrainno & \cellcolor{heatParam!64.99!white}4.90 & \cellcolor{heat11!57.16!white}4.97 & \cellcolor{heat12!60.75!white}2.81  \\
LingBot-VLA~\cite{wu2026pragmatic} & \pretrainyes & \cellcolor{heatParam!70.49!white}4.20 & \cellcolor{heat11!64.83!white}5.50 & \cellcolor{heat12!64.50!white}2.96  \\
GalaxeaVLA (G0)~\cite{jiang2026galaxy} & \pretrainyes & \cellcolor{heatParam!78.02!white}3.24 & \cellcolor{heat11!69.46!white}5.82 & \cellcolor{heat12!64.50!white}2.96  \\
GigaWorld-Policy~\cite{ni2026gigaworld} & \pretrainyes & \cellcolor{heatParam!10.44!white}11.85 & \cellcolor{heat11!74.96!white}6.20 & \cellcolor{heat12!72.25!white}3.27  \\
StarVLA-$\alpha$~\cite{ye2026starvla} & \pretrainno & \cellcolor{heatParam!68.13!white}4.50 & \cellcolor{heat11!77.86!white}6.40 & \cellcolor{heat12!71.50!white}3.24  \\
Xiaomi-Robotics-0~\cite{cai2026xiaomi} & \pretrainyes & \cellcolor{heatParam!66.56!white}4.70 & \cellcolor{heat11!85.53!white}6.93 & \cellcolor{heat12!95.00!white}\underline{4.18}  \\
X-WAM~\cite{xwam} & \pretrainyes & \cellcolor{heatParam!0.94!white}13.06 & \cellcolor{heat11!96.53!white}\underline{7.69} & \cellcolor{heat12!86.25!white}3.83  \\
\midrule
\rowcolor{black!4}\textbf{BiWAM} & \pretrainno & \cellcolor{heatParam!100.00!white}\textbf{0.44} & \cellcolor{heat11!100.00!white}\textbf{7.93} & \cellcolor{heat12!100.00!white}\textbf{4.38}  \\
\bottomrule
\end{tabular}
\par
\endgroup

\end{table}

\paragraph{Bimanual manipulation on RoboDojo.}
RoboDojo evaluates five complementary capabilities: generalization, precision, long-horizon execution, memory, and open tasks.
As shown in \cref{tab:robodojo-summary}, BiWAM achieves the highest average task-progress score and success rate among the compared policies while using fewer parameters.
Its precision results stand out, consistent with the proposed design's emphasis on arm-associated interactions.
The full per-capability results are provided in the supplementary material.

\paragraph{Single-arm manipulation on LIBERO-Plus.}
BiWAM achieves overall performance comparable to the evaluated single-arm policies~\cite{black2024pi_0,bu2025univla,cen2025worldvla,fastwam}, with results across all seven perturbations provided in the supplementary material.

\noindent\begin{minipage}{\columnwidth}
  \begingroup
\centering
\captionof{table}{\textbf{Real-world manipulation.} Success rates (\%) for each task; trial counts are per method.}
\label{tab:realworld}
\footnotesize
\renewcommand{\arraystretch}{1.08}
\setlength{\aboverulesep}{1.5pt}
\setlength{\belowrulesep}{1.5pt}
\setlength{\tabcolsep}{5pt}
\begin{tabular}{@{}lrrr@{}}
\toprule
Method & ID (\%) & OOD (\%) & Overall (\%) \\
\midrule
\multicolumn{4}{c}{\textit{Soft parcels} \enspace (80 trials: 40 ID, 40 OOD)} \\
$\pi_{0.5}$~\cite{intelligence2025pi_} & 82.50 & 65.00 & 73.75 \\
\rowcolor{black!4}\textbf{BiWAM} & 85.00 & 77.50 & 81.25 \\
\midrule
\multicolumn{4}{c}{\textit{Rigid parcels} \enspace (80 trials: 40 ID, 40 OOD)} \\
$\pi_{0.5}$~\cite{intelligence2025pi_} & 77.50 & 67.50 & 72.50 \\
\rowcolor{black!4}\textbf{BiWAM} & 82.50 & 72.50 & 77.50 \\
\midrule
\multicolumn{4}{c}{\textit{Box + toy} \enspace (20 trials: 10 ID, 10 OOD)} \\
$\pi_{0.5}$~\cite{intelligence2025pi_} & 30.00 & 10.00 & 20.00 \\
\rowcolor{black!4}\textbf{BiWAM} & 70.00 & 60.00 & 65.00 \\
\bottomrule
\end{tabular}
\par
\endgroup

\end{minipage}

\begin{figure*}[t]
  \centering
  \includegraphics[page=9,width=0.999\textwidth]{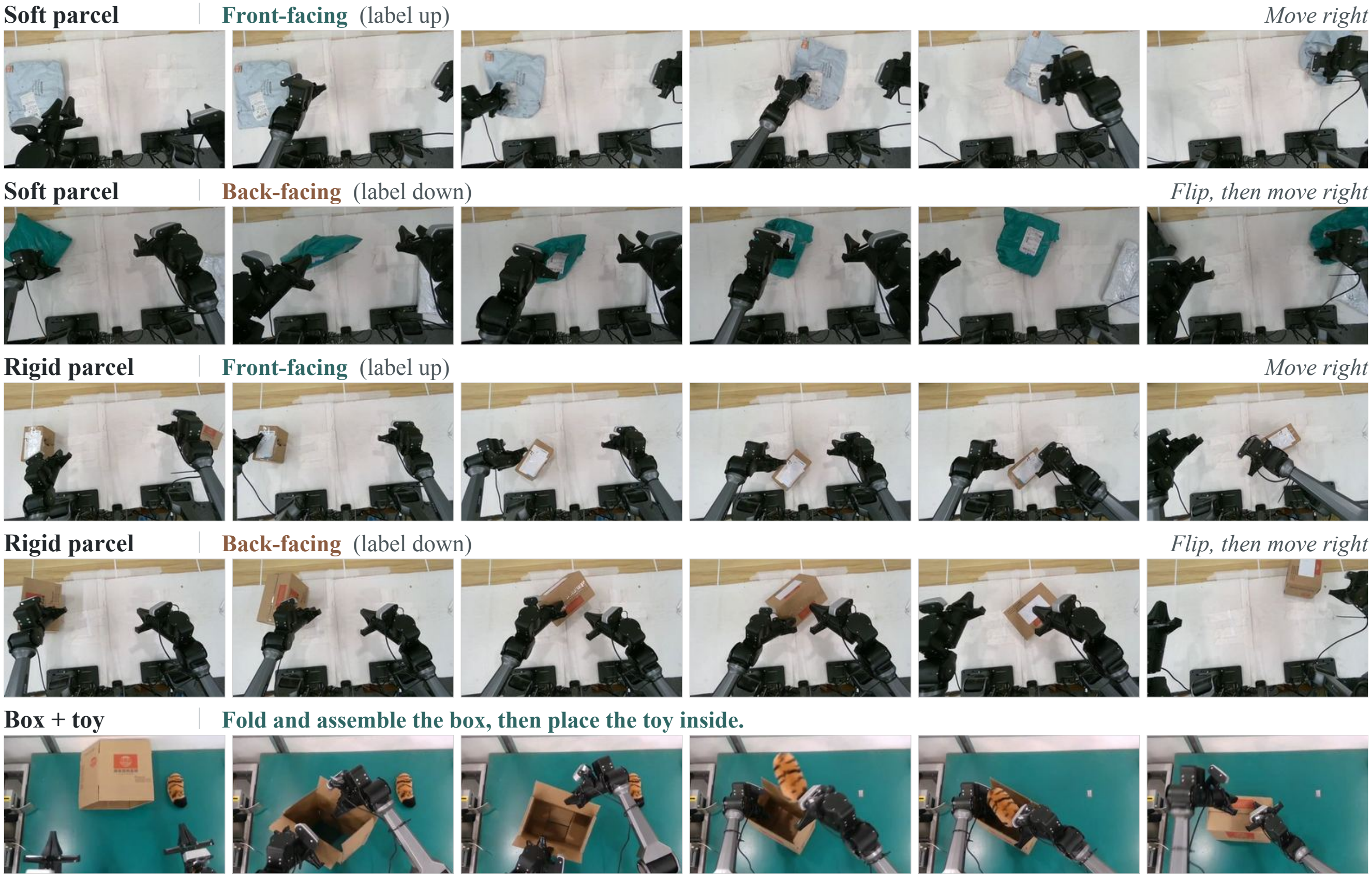}
  \caption{\textbf{Real-world manipulation.} Selected head-camera observations of soft- and rigid-parcel sorting and the box-and-toy task.}
  \label{fig:realworld_qualitative}
\end{figure*}

\subsection{Real-world evaluation}
\label{sec:realworld}

As shown in \cref{tab:realworld,fig:realworld_qualitative}, we evaluate BiWAM with task-specific checkpoints on soft- and rigid-parcel sorting and a box-and-toy task.
For parcel sorting, the robot moves each parcel from left to right with its label facing up, turning it when necessary.
For the box-and-toy task, the robot shapes a cardboard box, places a toy inside, and folds the flaps.
This sequence requires the arms to coordinate folding and object placement as the box changes shape.
Out-of-distribution (OOD) parcels are unseen during training, while in-distribution (ID) parcels follow the training distribution.
ID and OOD boxes differ in stiffness, with one and 1.5 corrugated cardboard layers, respectively.

BiWAM achieves higher completion rates than $\pi_{0.5}$ for both parcel types in ID and OOD settings, with a larger advantage on unseen soft parcels.
The box-and-toy examples further illustrate coordination across folding and object placement.
The ID and OOD settings assess generalization to both unseen parcels and changes in box stiffness.
The arm-associated state and consequence objectives are designed to preserve visual cues relevant to manipulation and its effects.
Evaluation details and additional execution examples are provided in the supplementary material.
\begin{figure*}[t]
  \centering
  \includegraphics[page=13,width=\textwidth]{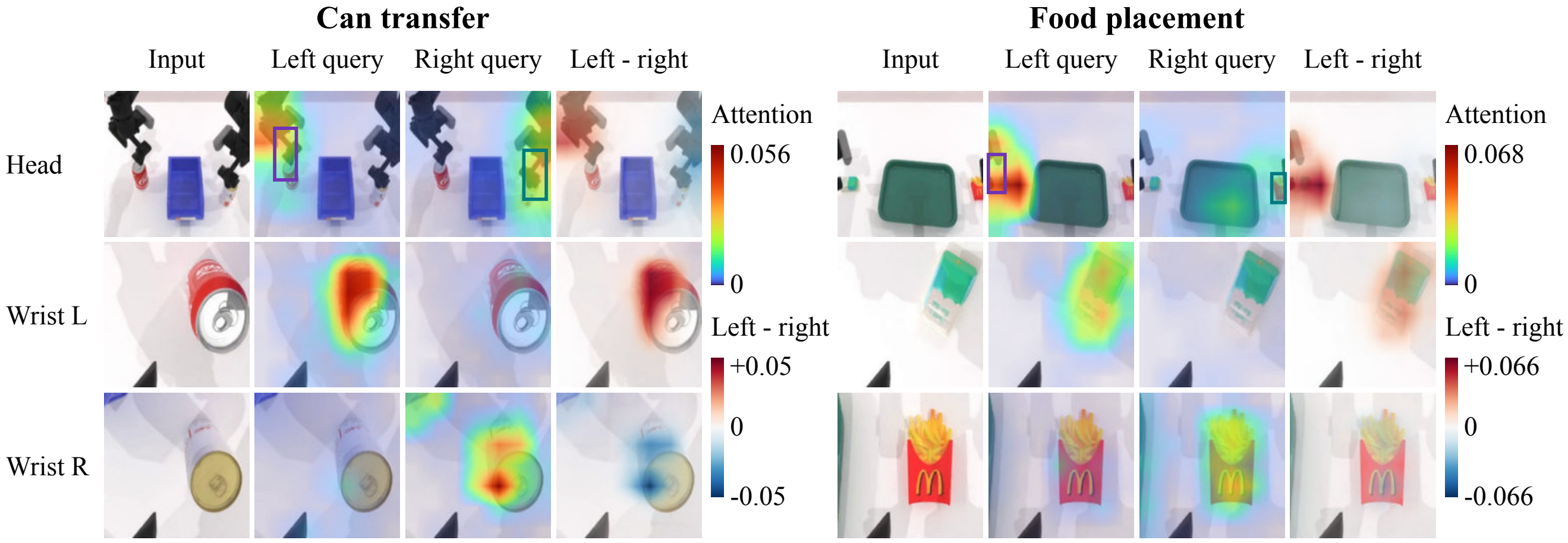}
  \caption{\textbf{Arm-associated attention on two demonstration frames.} Columns show input, left and right attention, and their difference; red indicates greater left-arm attention. Boxes mark demonstration-derived workspaces.}
  \label{fig:arm_attention}
\end{figure*}

\subsection{Ablation studies}
\label{sec:ablation}

We study state learning (S), consequence prediction (C), and temporal interaction (T) on RoboTwin 2.0, as shown in \cref{tab:ablation}.
B0 removes the learned arm states and consequence tokens while retaining the shared, time-causal dual-arm expert.
The full model improves on B0 in both settings, supporting the combined design of state learning \mbox{and consequence modeling}.

\begin{table}[t]
  \begingroup
\centering
\captionof{table}{\textbf{Ablation on RoboTwin 2.0.} Success rates (\%); bold/underline denote best/second-best.}
\label{tab:ablation}
\footnotesize
\renewcommand{\arraystretch}{1.08}
\setlength{\aboverulesep}{1.5pt}
\setlength{\belowrulesep}{1.5pt}
\setlength{\tabcolsep}{2pt}
\begin{tabular}{@{}l@{\hspace{4pt}}lrrr@{}}
\toprule
ID & Configuration & Clean $\uparrow$ & Random $\uparrow$ & Average $\uparrow$ \\
\midrule
B0 & Action-only VLA & \cellcolor{heat1!0.81!white}68.72 & \cellcolor{heat2!55.94!white}47.00 & \cellcolor{heat3!30.21!white}57.86 \\
\midrule
\multicolumn{5}{@{}l}{\textit{Arm-associated states}} \\
S0 & No arm-state tokens & \cellcolor{heat1!20.97!white}69.22 & \cellcolor{heat2!59.77!white}47.20 & \cellcolor{heat3!40.47!white}58.21 \\
S1 & Shared scene states & \cellcolor{heat1!39.52!white}69.68 & \cellcolor{heat2!63.60!white}\underline{47.40} & \cellcolor{heat3!50.15!white}\underline{58.54} \\
S2 & Global head-view target & \cellcolor{heat1!22.58!white}69.26 & \cellcolor{heat2!26.82!white}45.48 & \cellcolor{heat3!15.84!white}57.37 \\
\midrule
\multicolumn{5}{@{}l}{\textit{Consequence prediction}} \\
C0 & No consequence tokens & \cellcolor{heat1!62.90!white}\underline{70.26} & \cellcolor{heat2!34.10!white}45.86 & \cellcolor{heat3!36.07!white}58.06 \\
\midrule
\multicolumn{5}{@{}l}{\textit{Temporal interaction}} \\
T0 & Joint bidirectional & \cellcolor{heat1!35.48!white}69.58 & \cellcolor{heat2!0.00!white}44.08 & \cellcolor{heat3!0.00!white}56.83 \\
T1 & Bidirectional actions & \cellcolor{heat1!25.81!white}69.34 & \cellcolor{heat2!41.76!white}46.26 & \cellcolor{heat3!28.45!white}57.80 \\
T2 & Bidirectional consequences & \cellcolor{heat1!46.77!white}69.86 & \cellcolor{heat2!52.49!white}46.82 & \cellcolor{heat3!44.28!white}58.34 \\
T3 & Bidirectional action/future & \cellcolor{heat1!0.00!white}68.70 & \cellcolor{heat2!17.62!white}45.00 & \cellcolor{heat3!0.59!white}56.85 \\
\midrule
\rowcolor{black!4}\multicolumn{2}{@{}l}{\textbf{BiWAM}} & \cellcolor{heat1!100.00!white}\textbf{71.18} & \cellcolor{heat2!100.00!white}\textbf{49.30} & \cellcolor{heat3!100.00!white}\textbf{60.24} \\
\bottomrule
\end{tabular}
\par
\endgroup

\end{table}

\paragraph{Arm-associated states.}
S0 removes ArmPool and current-state supervision while retaining consequence prediction and direct visual-language context throughout training.
S1 instead uses shared scene-state and consequence tokens, with common current and future targets combining global head-view features and both wrist-view features.
S2 retains separate arm states and wrist targets, but replaces the head-view workspace target with a global feature at both current and future offsets.
The comparison with S1 supports the combined use of arm-associated representations and targets, while S2 supports workspace-specific head-view supervision.
Arm-specific queries read from the same scene, while workspace supervision encourages each state to retain information relevant to its corresponding arm. The comparison with S2 suggests that this localization remains useful even when separate arm states and wrist-view targets are already in place.

\paragraph{Consequence prediction.}
C0 retains state learning but removes the consequence tokens and future-feature supervision at all offsets.
Its lower success, especially under randomization, supports the combined use of consequence representations and their predictive training objective. Since C0 removes both, this comparison assesses the consequence pathway as a whole.

\paragraph{Temporal interaction.}
T0 relaxes the temporal restrictions among action and consequence tokens.
T1, T2, and T3 relax only the action--action, consequence--consequence, and action--consequence restrictions, respectively.
All perform below the full model; among the partial relaxations, T3 incurs the largest decrease in both conditions.
T3 permits bidirectional attention across the temporal action--consequence boundary. Together with C0, this result supports learning consequence representations and organizing their interaction with actions along the shared timeline.
The supplement details each variant and the visibility rules.

\subsection{Inference efficiency}
\label{sec:inference-efficiency}

As shown in \cref{tab:inference-efficiency}, BiWAM combines a compact model with low GPU memory use and high inference frequency.
In the local RTX 4090 profile, it generates a bimanual action chunk using four flow-matching steps, with memory measured as peak PyTorch allocation.
Fast action-chunk generation supports efficient policy deployment for bimanual manipulation, including soft- and rigid-parcel sorting.
The supplement details flow sampling.

\noindent\begin{minipage}{\columnwidth}
  \begingroup
\centering
\captionsetup{hypcap=false}
\captionof{table}{\textbf{Inference efficiency on RTX 4090.} Bold and underline mark the best and second-best numerical values.}
\label{tab:inference-efficiency}
\footnotesize
\renewcommand{\arraystretch}{1.08}
\setlength{\aboverulesep}{1.5pt}
\setlength{\belowrulesep}{1.5pt}
\setlength{\tabcolsep}{2.5pt}
\newcommand{\pcol}[2]{\cellcolor{heatParam!#1!white}#2}
\newcommand{\mcol}[2]{\cellcolor{heat1!#1!white}#2}
\newcommand{\fcol}[2]{\cellcolor{heat2!#1!white}#2}
\begin{tabular}{@{}lrrr@{}}
\toprule
Method & Params (B) $\downarrow$ & GPU Mem. (GB) $\downarrow$ & Infer. Freq. (Hz) $\uparrow$ \\
\midrule
OpenVLA~\cite{pmlr-v270-kim25c} & \pcol{42.51}{7.00} & \mcol{17.57}{15.10} & \fcol{19.59}{7.90} \\
$\pi_0$~\cite{black2024pi_0} & \pcol{73.18}{3.50} & \mcol{0.00}{17.90} & \fcol{43.41}{11.50} \\
$\pi_{0.5}$~\cite{intelligence2025pi_} & \pcol{74.93}{3.30} & \mcol{52.51}{9.53} & \fcol{14.89}{7.19} \\
SmolVLA~\cite{shukor2025smolvla} & \pcol{99.91}{\underline{0.45}} & \mcol{99.75}{\underline{2.00}} & \fcol{51.36}{12.70} \\
Evo-1~\cite{evoone} & \pcol{97.11}{0.77} & \mcol{97.87}{2.30} & \fcol{75.84}{\underline{16.40}} \\
Fast-WAM~\cite{fastwam} & \pcol{0.00}{11.85} & \mcol{26.47}{13.68} & \fcol{0.00}{4.94} \\
Evo-Depth~\cite{evodepth} & \pcol{95.97}{0.90} & \mcol{92.22}{3.20} & \fcol{48.71}{12.30} \\
Light-WAM~\cite{lightwam} & \pcol{86.33}{2.00} & \mcol{84.69}{4.40} & \fcol{59.17}{13.88} \\
\midrule
\rowcolor{black!4}
\textbf{BiWAM} & \pcol{100.00}{\textbf{0.44}} & \mcol{100.00}{\textbf{1.96}} & \fcol{100.00}{\textbf{20.05}} \\
\bottomrule
\end{tabular}
\par
\endgroup

\end{minipage}

\subsection{Attention analysis}
\label{sec:attention_visualization}

As shown in \cref{fig:arm_attention}, left- and right-arm queries assign different weights to the shared visual context in two RoboTwin demonstrations.
In the wrist views, attention highlights the manipulated objects, consistent with the intended arm-associated state representation. Head-view queries highlight their respective arms and cues relevant to arm motion.
The head-view workspace boxes are derived from demonstrations and overlaid after inference. Each task uses \mbox{its own attention scale}.

In the supplementary material, we further analyze approximate attention paths through arm-state tokens and direct action--consequence attention. The visualizations compare both arms and multiple positions within the action chunk.
Both types of queries show attention paths through the states of both arms, including their respective wrist views, and action queries attend to available consequence tokens.
These patterns are consistent with the proposed design, in which arm-associated visual states are available to joint consequence prediction and \mbox{subsequent action generation}.

\FloatBarrier
\section{Conclusion}

We presented BiWAM, a lightweight world-action model for bimanual manipulation with only $0.44$B active parameters.
It learns arm-associated visual states and \mbox{predicts} their evolution under joint candidate actions, with causal attention connecting intermediate consequences to subsequent actions.
Experiments on RoboTwin 2.0 show strong clean and randomized performance after clean-only training, while single-arm perturbation tests and real-world bimanual manipulation demonstrate the model's \mbox{applicability across settings}.

{
\small
\bibliographystyle{biwam}
\bibliography{references}
}
\clearpage
\maketitlesupplementary
\section{Implementation details}
\label{sec:implementation}

\begin{figure*}[t]
  \centering
  \includegraphics[page=5,width=\textwidth]{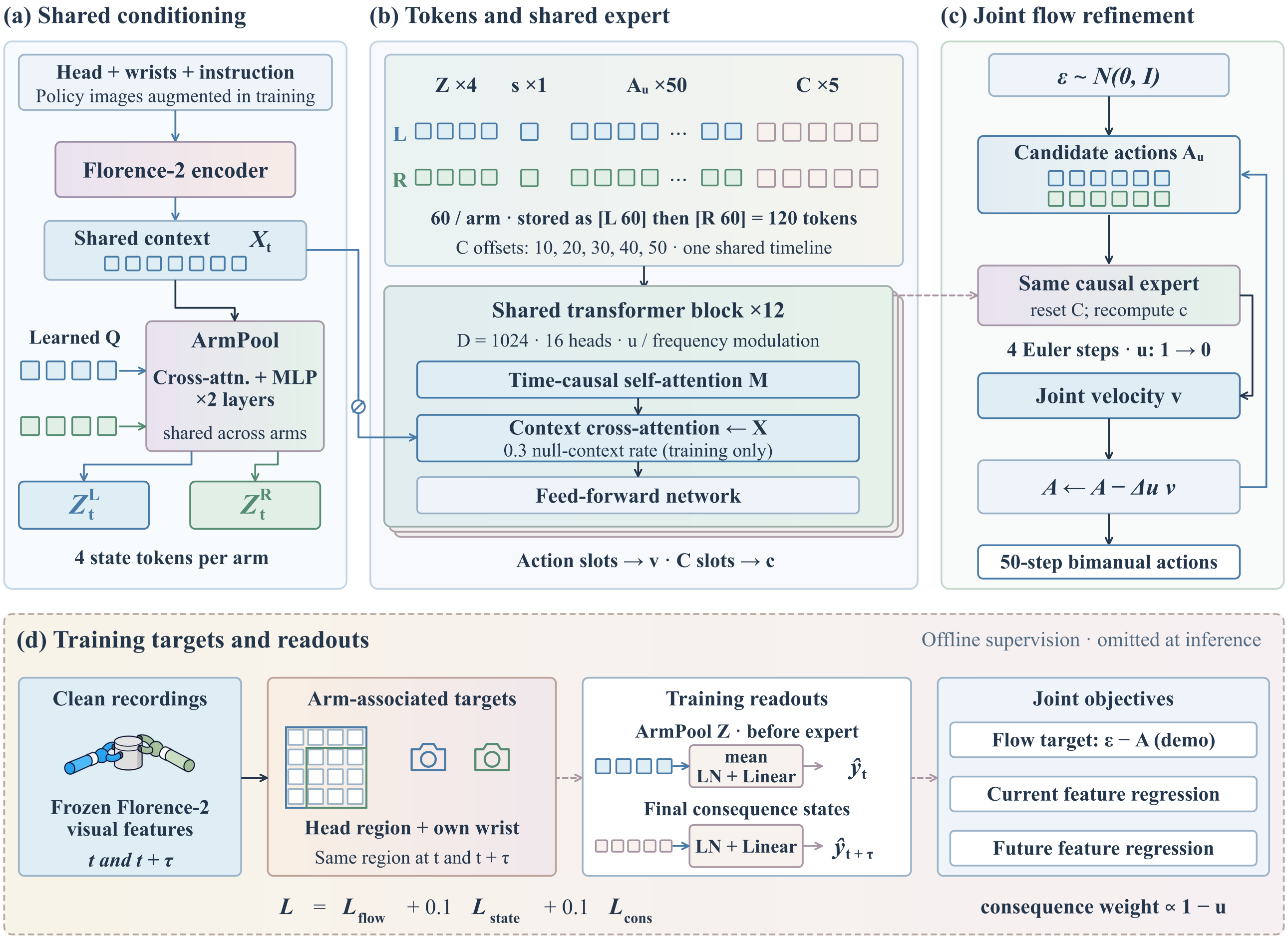}
  \caption{\textbf{Detailed computation and supervision.} (a) Shared visual-language conditioning produces arm states. (b) Both arms' state, proprioception, action, and consequence tokens enter one time-causal expert. (c) The expert recomputes consequences while refining joint actions. (d) Frozen features from clean frames supervise current and future states; the teacher and feature prediction heads are omitted at inference.}
  \label{fig:supp_overview}
\end{figure*}

\cref{fig:supp_overview} illustrates the shared conditioning, expert inputs, flow refinement, and training supervision described below.

\subsection{Training recipe}
\label{sec:training_recipe}

\Cref{tab:training_recipe} summarizes the RoboTwin clean-only training configuration for the base BiWAM.
Across 50 tasks, clean-only training uses 50 demonstration trajectories per task, for a total of 2,500.

BiWAM uses Florence-2-base and initializes its action expert with FLOWER policy weights.
Training uses eight NVIDIA H20 GPUs.
For the base BiWAM, head and wrist camera inputs are resized to 224$\times$224.
Image augmentation includes background changes and in-batch distractor patches; targets use unaugmented frames.
BiWAM-L uses Florence-2-large with 384-pixel policy inputs.
For real-world training, BiWAM uses 111 soft-parcel, 341 rigid-parcel, and 858 box-and-toy demonstrations.

\begin{table}[t]
  \centering
  \caption{\textbf{RoboTwin clean-only training configuration.} Batch sizes in the device row are per device.}
  \label{tab:training_recipe}
  \small
  \setlength{\tabcolsep}{3pt}
  \begin{tabular}{@{}lc@{}}
    \toprule
    Setting & Clean-only \\
    \midrule
    Demonstrations & 2,500 clean \\
    Training duration & 10 epochs \\
    Devices $\times$ batch & $8\times64$ \\
    Global batch size & 512 \\
    Head learning rate & $3.46\times10^{-4}$ \\
    VLM learning rate & $6.9\times10^{-5}$ \\
    Warmup & 500 steps \\
    Optimizer & AdamW, weight decay $0.01$ \\
    Learning-rate schedule & Warmup $\times$ cosine decay to $10\%$ \\
    Gradient clipping & Global norm $1.0$ \\
    Precision & bfloat16 mixed precision \\
    Context dropout & $0.3$ \\
    Loss weights $\lambda_s,\lambda_c$ & $0.1,\ 0.1$ \\
    \bottomrule
  \end{tabular}
\end{table}

\subsection{Visual targets and prediction heads}
\label{sec:target_details}

For RoboTwin, a frozen Florence visual encoder precomputes features from unaugmented head and wrist images.
Head features are pooled to a $4\times4$ grid, and each wrist feature is spatially averaged.
At observation time $t$, for each arm $a\in\{\mathrm{L},\mathrm{R}\}$, we project its demonstrated end-effector path over the full action chunk into the head view to define a work-region box $r_t^a$.
Normalized cell-overlap weights aggregate the head-grid features within this region.
The same weights are used for the current frame and each future offset; offsets beyond an episode use its final frame.

Let $o_{t+\tau}$ denote the unaugmented observation at offset $\tau$, $F_{t+\tau,j}^{\mathrm{h}}$ the head-grid feature at cell $j$, $\omega_{t,j}^a$ its region weight, and $\bar F_{t+\tau}^{\mathrm{w},a}$ the mean wrist feature.
The target components in Eq.~(2) of the main paper are
\begin{equation}
\begin{aligned}
 \phi_{\mathrm{h}}(o_{t+\tau};r_t^a)
   &=\operatorname{LN}\!\left(
       \sum_j\omega_{t,j}^a
       \operatorname{LN}(F_{t+\tau,j}^{\mathrm{h}})
      \right),\\
 \phi_{\mathrm{w}}^a(o_{t+\tau})
   &=\operatorname{LN}(\bar F_{t+\tau}^{\mathrm{w},a}),
\end{aligned}
\label{eq:target_components}
\end{equation}
Here $\operatorname{LN}$ denotes layer normalization, $\mathcal{T}$ is the set of future offsets, and $\tau\in\{0\}\cup\mathcal{T}$, with zero denoting the current frame.

The arm-state encoder applies two cross-attention and feed-forward blocks with weights shared across arms.
Each arm has $M=4$ learned queries, which read the common visual-language context and produce state tokens $Z_{t,m}^a$ indexed by $m=1,\ldots,M$.
The current-state prediction head $g_s$ produces
$\hat y_t^a=g_s(M^{-1}\sum_m Z_{t,m}^a)$,
and the consequence prediction head $g_c$ produces
$\hat y_{t+\tau}^a(u)=g_c(c_\tau^a(u))$,
where $c_\tau^a(u)$ is the final consequence hidden state computed from the candidate action chunk at flow time $u$.
Both prediction heads apply layer normalization followed by a linear projection.
Direct visual-language context is replaced with a learned null context with probability $0.3$ during training, after the arm states have been computed.

\subsection{Shared expert inputs and visibility}
\label{sec:expert_details}

The shared action expert contains 12 Transformer blocks of width 1024.
For each arm, its input is
\begin{equation}
 [\,Z_t^a,\ e_s^a(s_t^a),\ e_a^a(A_u^a),\ Q_c^a\,],
 \qquad Q_c^a=\{q_\tau^a:\tau\in\mathcal{T}\},
 \label{eq:sequence}
\end{equation}
Here $a\in\{\mathrm{L},\mathrm{R}\}$ denotes the arm, $Z_t^a$ its visual state tokens, $s_t^a$ its proprioception, and $A_u^a$ its candidate actions at flow time $u$. The arm-specific projections $e_s^a$ and $e_a^a$ embed proprioception and actions, respectively. The set $Q_c^a$ contains learned consequence queries $q_\tau^a$, whose final expert hidden states are denoted by $c_\tau^a$ in the main paper.
The left-arm sequence is followed by the right-arm sequence.
Arm embeddings distinguish the two groups, and temporal positions are shared across arms.
The implementation uses an action horizon $H=50$ and $\mathcal{T}=\{10,20,30,40,50\}$, giving 60 positions per arm.
The expert reads the visual-language context through cross-attention, and separate action output projections recover the two arm velocities.

For self-attention, current states and proprioception have time zero, action position $p\in\{0,\ldots,H-1\}$ has time $p+1$, and consequence $c_\tau$ has time $\tau+\tfrac12$.
Keys later than the query are blocked across both arms, implementing Eq.~(3) of the main paper independently of storage order.
Consequences can read current states, earlier joint actions, and consequences at the same or earlier offsets.
Actions can read current states, preceding or synchronous actions, and available consequences.
The consequence at $\tau=H$ provides terminal supervision, with no later action inside the chunk.

\subsection{Training objectives}
\label{sec:loss_details}

Let a batch contain $B$ examples indexed by $i$.
For demonstration chunk $A_i$, standard Gaussian noise $\epsilon_i$, and flow time $u_i\in[0,1]$, the candidate input is
\begin{equation}
 A_{i,u_i}=(1-u_i)A_i+u_i\epsilon_i.
 \label{eq:flow_interpolation}
\end{equation}
The expert predicts velocity $v_{\theta,i}$ with target $\epsilon_i-A_i$, where $\theta$ denotes the model parameters.
Here $p\in\{0,\ldots,H-1\}$ indexes action positions; $v_{\theta,i,p}$ and $(\epsilon_i-A_i)_p$ are the corresponding velocity and target, $m_{i,p}$ masks invalid positions, and $D_A=14$ is the bimanual action dimension. The flow loss is
\begin{equation}
 \mathcal{L}_{\mathrm{flow}}=
 \frac{\sum_{i,p}m_{i,p}
       \|v_{\theta,i,p}-(\epsilon_i-A_i)_p\|_2^2}
      {\max\!\left(D_A\sum_{i,p}m_{i,p},\,1\right)}.
 \label{eq:flow}
\end{equation}

Let $d(x,y)$ be mean squared error over the concatenated head-region and wrist teacher-feature dimensions, and let $K=|\mathcal{T}|$. For each sample, $t$ denotes its observation time, $a\in\{\mathrm{L},\mathrm{R}\}$ indexes the arms, and $\tau\in\mathcal{T}$ indexes future offsets.
The two predictive losses are
\begin{equation}
\begin{aligned}
 \mathcal{L}_{\mathrm{state}}
   &=\frac{1}{2B}\sum_{i,a}
       d(\hat y_{i,t}^a,y_{i,t}^a),\\
 \mathcal{L}_{\mathrm{cons}}
   &=\frac{1}{2BK}\sum_{i,a,\tau}
       w_i\,d(\hat y_{i,t+\tau}^a(u_i),y_{i,t+\tau}^a).
\end{aligned}
\label{eq:predictive}
\end{equation}
Both losses average over arms and visual components; $\mathcal{L}_{\mathrm{cons}}$ also averages over future offsets.
Its example weights are
\begin{equation}
 w_i=\frac{1-u_i}{\max\!\left(B^{-1}\sum_j(1-u_j),\,10^{-6}\right)}.
 \label{eq:consequence_weight}
\end{equation}
where $j$ indexes examples in the batch.
The weighting emphasizes candidates near the demonstration, with $u_i=0$ denoting data and $u_i=1$ noise.
We use $\lambda_s=\lambda_c=0.1$ in Eq.~(4) of the main paper.

\subsection{Flow sampling}
\label{sec:sampling_details}

Inference starts from a standard Gaussian action chunk $A_{u_S}$, with $u_S=1$.
Using $S$ Euler steps, let $u_k=k/S$ for $k=S,\ldots,1$. The update is
\begin{equation}
 A_{u_{k-1}}=A_{u_k}
     -\frac{1}{S}
      v_\theta(A_{u_k},u_k\mid X_t,Z_t,s_t).
 \label{eq:sampling}
\end{equation}
Here $v_\theta$ is the expert's predicted velocity, conditioned on visual-language context $X_t$, arm states $Z_t$, and proprioception $s_t$.
We use $S=4$ and clip the final normalized action chunk to $[-1,1]$.
The context and arm states are encoded once. At each velocity evaluation, the same learned consequence queries are used as inputs, and their hidden states are recomputed from the updated candidate actions.

\subsection{Ablation variants}
\label{sec:ablation_details}

The RoboTwin ablations use clean demonstrations and are evaluated in both clean and randomized scenes.
They study the roles of arm-associated states, consequence prediction, and temporal attention in the shared expert.
B0 retains Florence, proprioception, the shared dual-arm action expert, and its action-time mask, but removes arm-state and consequence tokens and their visual prediction objectives.

\paragraph{State learning.}
S0 removes ArmPool and current-state supervision while retaining consequence prediction; direct visual-language context remains available throughout training.
S1 instead tests whether a shared scene representation can replace arm-associated states: it replaces the arm-associated state and consequence tokens with shared scene tokens.
Its current and future targets concatenate global head-view features with both wrist-view features.
S2 retains separate arm states and wrist targets, but uses a global head-view target for both arms at the current and future offsets, isolating the role of workspace-specific supervision.

\paragraph{Consequence prediction.}
C0 retains arm-state learning but removes consequence tokens and future-feature supervision from the expert.
B0 and C0 therefore test different scopes: B0 removes both predictive components, while C0 retains the current-state representation.

\paragraph{Temporal interaction.}
T0 removes temporal restrictions within the joint action--consequence block, while preserving the visibility of current-state and proprioception positions.
T1 relaxes action--action visibility, T2 relaxes consequence--consequence visibility, and T3 relaxes both directions between action and consequence positions.
These variants relax visibility constraints rather than remove the corresponding tokens or attention connections.
The remaining temporal restrictions are retained in each partial variant.

\section{Additional simulation results}
\label{sec:robodojo}

\subsection{RoboDojo}

As shown in \cref{tab:robodojo}, RoboDojo evaluates five capabilities: generalization, precision, long-horizon execution, memory, and open tasks.
Following the official evaluation protocol, we report task-progress Score and success rate (SR) for each capability.

Across three evaluation seeds, BiWAM achieves the highest listed overall Score and SR, with particularly strong performance on precision tasks.
These metrics provide complementary views of task progress and completed tasks.
Performance varies across capabilities, with open tasks remaining especially challenging.

\subsection{LIBERO-Plus}

\cref{tab:libero-plus} reports the complete results of the single-arm adaptation across seven perturbation types, aggregating success over 10,030 evaluation instances.
The evaluation varies the camera viewpoint, robot state, language, lighting, background, image noise, and scene layout.
BiWAM attains the highest listed success under camera perturbations, while performance varies across the other conditions.

\subsection{Qualitative simulation examples}
\label{sec:qualitative}

\begin{figure*}[t]
  \centering
  \includegraphics[page=7,width=\textwidth]{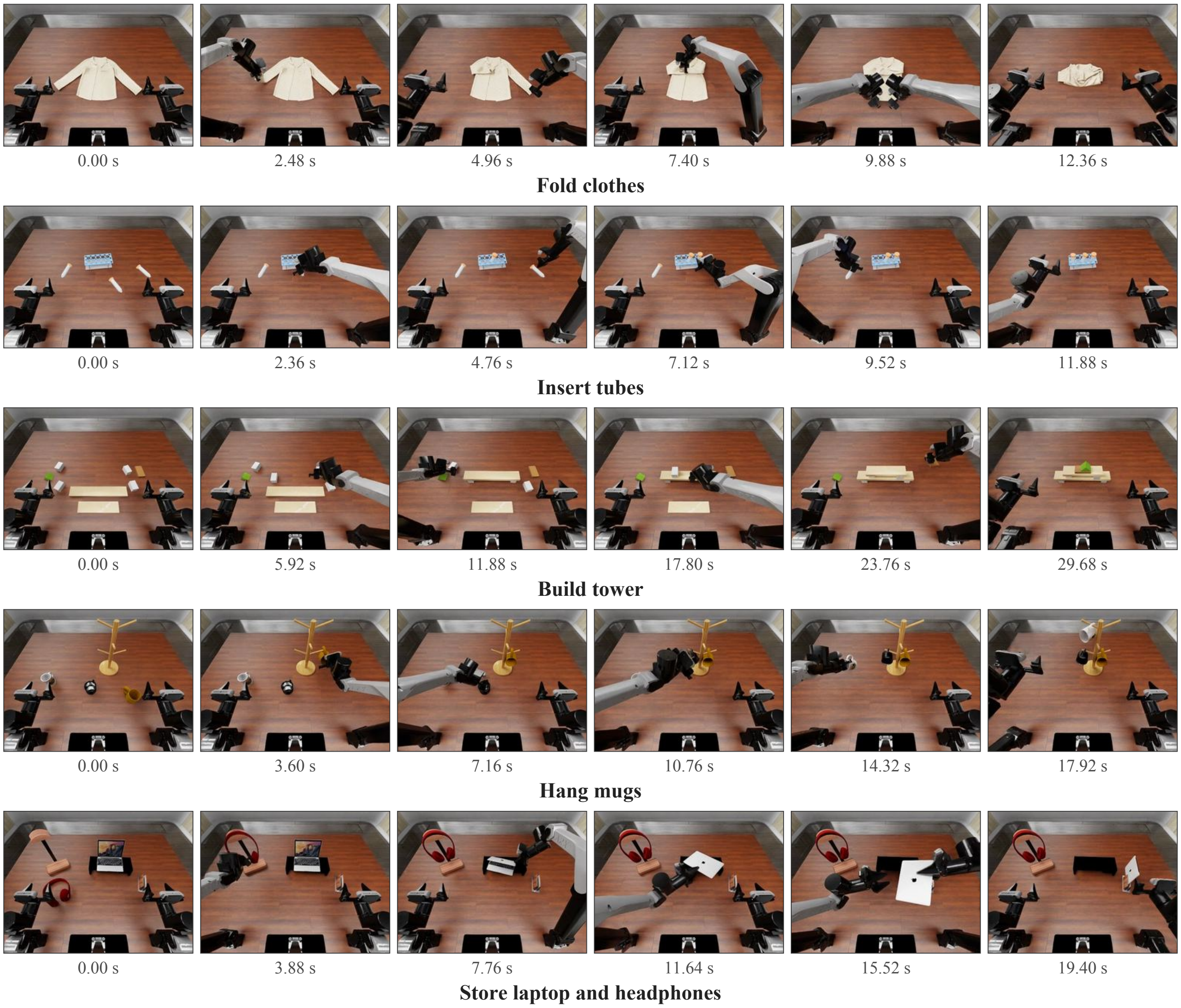}
  \caption{\textbf{RoboDojo.} Representative qualitative results.}
  \label{fig:qual_robodojo}
\end{figure*}

\cref{fig:qual_robotwin} shows RoboTwin bimanual and multistage tasks, including lifting a pot and stacking objects.
\cref{fig:qual_robodojo} illustrates RoboDojo tasks such as cloth folding, tube insertion, and multi-object manipulation.
\cref{fig:qual_libero_plus} presents LIBERO-Plus single-arm tasks such as spatial selection, object placement, and drawer manipulation.

\begin{figure*}[p]
  \begingroup
\centering
\captionof{table}{\textbf{RoboDojo.} Score and success rate (\%) across five dimensions.}
\label{tab:robodojo}
\footnotesize
\renewcommand{\arraystretch}{1.08}
\setlength{\aboverulesep}{1.5pt}
\setlength{\belowrulesep}{1.5pt}
\setlength{\tabcolsep}{2pt}
\begin{tabular}{@{}lcr*{12}{r}@{}}
\toprule
 & & & \multicolumn{2}{c}{Generalization} & \multicolumn{2}{c}{Precision} & \multicolumn{2}{c}{Long horizon} & \multicolumn{2}{c}{Memory} & \multicolumn{2}{c}{Open} & \multicolumn{2}{c}{Average} \\
\cmidrule(lr){4-5}\cmidrule(lr){6-7}\cmidrule(lr){8-9}\cmidrule(lr){10-11}\cmidrule(lr){12-13}\cmidrule(lr){14-15}
Method & Pretrain & Params (B) & Score & SR & Score & SR & Score & SR & Score & SR & Score & SR & Score & SR \\
\midrule
MolmoAct2~\cite{fang2026molmoact2} & \pretrainyes & \cellcolor{heatParam!63.81!white}5.05 & \cellcolor{heat1!0.00!white}0.39 & \cellcolor{heat2!0.00!white}0.06 & \cellcolor{heat3!0.00!white}0.45 & \cellcolor{heat4!0.00!white}0.00 & \cellcolor{heat5!6.77!white}2.32 & \cellcolor{heat6!0.00!white}0.00 & \cellcolor{heat7!0.00!white}1.02 & \cellcolor{heat8!2.83!white}1.00 & \cellcolor{heat9!100.00!white}\textbf{0.91} & \cellcolor{heat10!100.00!white}\textbf{0.83} & \cellcolor{heat11!0.00!white}1.02 & \cellcolor{heat12!0.00!white}0.38 \\
LDA-1B~\cite{lyu2026lda} & \pretrainyes & \cellcolor{heatParam!61.30!white}5.37 & \cellcolor{heat1!4.55!white}0.71 & \cellcolor{heat2!2.00!white}0.17 & \cellcolor{heat3!16.05!white}3.21 & \cellcolor{heat4!4.88!white}0.50 & \cellcolor{heat5!4.31!white}1.92 & \cellcolor{heat6!0.88!white}0.08 & \cellcolor{heat7!20.00!white}2.08 & \cellcolor{heat8!22.88!white}1.78 & \cellcolor{heat9!0.00!white}0.00 & \cellcolor{heat10!0.00!white}0.00 & \cellcolor{heat11!8.10!white}1.58 & \cellcolor{heat12!3.25!white}0.51 \\
SmolVLA (single-task)~\cite{shukor2025smolvla} & \pretrainyes & \cellcolor{heatParam!99.92!white}\underline{0.45} & \cellcolor{heat1!18.47!white}1.69 & \cellcolor{heat2!21.09!white}1.22 & \cellcolor{heat3!14.07!white}2.87 & \cellcolor{heat4!3.22!white}0.33 & \cellcolor{heat5!0.00!white}1.22 & \cellcolor{heat6!2.75!white}0.25 & \cellcolor{heat7!43.96!white}3.35 & \cellcolor{heat8!39.85!white}2.44 & \cellcolor{heat9!0.00!white}0.00 & \cellcolor{heat10!0.00!white}0.00 & \cellcolor{heat11!11.72!white}1.83 & \cellcolor{heat12!11.75!white}0.85 \\
InternVLA-A1~\cite{internvla_a1} & \pretrainyes & \cellcolor{heatParam!79.04!white}3.11 & \cellcolor{heat1!35.23!white}2.87 & \cellcolor{heat2!32.18!white}1.83 & \cellcolor{heat3!14.83!white}3.00 & \cellcolor{heat4!8.98!white}0.92 & \cellcolor{heat5!21.97!white}4.79 & \cellcolor{heat6!12.89!white}1.17 & \cellcolor{heat7!10.57!white}1.58 & \cellcolor{heat8!11.31!white}1.33 & \cellcolor{heat9!18.68!white}0.17 & \cellcolor{heat10!20.48!white}0.17 & \cellcolor{heat11!21.13!white}2.48 & \cellcolor{heat12!17.50!white}1.08 \\
GR00T-N1.7~\cite{bjorck2025gr00t} & \pretrainyes & \cellcolor{heatParam!78.81!white}3.14 & \cellcolor{heat1!25.14!white}2.16 & \cellcolor{heat2!21.09!white}1.22 & \cellcolor{heat3!12.15!white}2.54 & \cellcolor{heat4!6.54!white}0.67 & \cellcolor{heat5!43.57!white}8.30 & \cellcolor{heat6!39.43!white}3.58 & \cellcolor{heat7!0.75!white}1.06 & \cellcolor{heat8!0.00!white}0.89 & \cellcolor{heat9!19.78!white}0.18 & \cellcolor{heat10!20.48!white}0.17 & \cellcolor{heat11!26.48!white}2.85 & \cellcolor{heat12!23.25!white}1.31 \\
Fast-WAM~\cite{fastwam} & \pretrainno & \cellcolor{heatParam!10.44!white}11.85 & \cellcolor{heat1!27.70!white}2.34 & \cellcolor{heat2!19.09!white}1.11 & \cellcolor{heat3!8.78!white}1.96 & \cellcolor{heat4!0.00!white}0.00 & \cellcolor{heat5!48.74!white}9.14 & \cellcolor{heat6!56.94!white}5.17 & \cellcolor{heat7!47.74!white}3.55 & \cellcolor{heat8!65.55!white}3.44 & \cellcolor{heat9!46.15!white}0.42 & \cellcolor{heat10!50.60!white}0.42 & \cellcolor{heat11!35.60!white}3.48 & \cellcolor{heat12!41.25!white}2.03 \\
$\pi_0$~\cite{black2024pi_0} & \pretrainyes & \cellcolor{heatParam!77.55!white}3.30 & \cellcolor{heat1!50.43!white}3.94 & \cellcolor{heat2!45.45!white}2.56 & \cellcolor{heat3!18.08!white}3.56 & \cellcolor{heat4!7.32!white}0.75 & \cellcolor{heat5!30.58!white}6.19 & \cellcolor{heat6!22.03!white}2.00 & \cellcolor{heat7!46.23!white}3.47 & \cellcolor{heat8!31.36!white}2.11 & \cellcolor{heat9!27.47!white}0.25 & \cellcolor{heat10!30.12!white}0.25 & \cellcolor{heat11!35.60!white}3.48 & \cellcolor{heat12!28.75!white}1.53 \\
ABot-M0~\cite{yang2026abot} & \pretrainyes & \cellcolor{heatParam!56.83!white}5.94 & \cellcolor{heat1!75.85!white}5.73 & \cellcolor{heat2!62.55!white}3.50 & \cellcolor{heat3!29.36!white}5.50 & \cellcolor{heat4!17.07!white}1.75 & \cellcolor{heat5!16.86!white}3.96 & \cellcolor{heat6!5.51!white}0.50 & \cellcolor{heat7!26.79!white}2.44 & \cellcolor{heat8!34.19!white}2.22 & \cellcolor{heat9!79.12!white}0.72 & \cellcolor{heat10!80.72!white}0.67 & \cellcolor{heat11!38.35!white}3.67 & \cellcolor{heat12!33.75!white}1.73 \\
AHA-WAM~\cite{cai2026aha} & \pretrainno & \cellcolor{heatParam!0.00!white}13.18 & \cellcolor{heat1!76.70!white}5.79 & \cellcolor{heat2!58.55!white}3.28 & \cellcolor{heat3!31.45!white}5.86 & \cellcolor{heat4!23.61!white}2.42 & \cellcolor{heat5!45.48!white}8.61 & \cellcolor{heat6!29.41!white}2.67 & \cellcolor{heat7!36.79!white}2.97 & \cellcolor{heat8!48.59!white}2.78 & \cellcolor{heat9!96.70!white}\underline{0.88} & \cellcolor{heat10!100.00!white}\textbf{0.83} & \cellcolor{heat11!54.99!white}4.82 & \cellcolor{heat12!50.25!white}2.39 \\
EventVLA~\cite{yang2026eventvla} & \pretrainno & \cellcolor{heatParam!64.99!white}4.90 & \cellcolor{heat1!50.43!white}3.94 & \cellcolor{heat2!34.18!white}1.94 & \cellcolor{heat3!56.28!white}\underline{10.13} & \cellcolor{heat4!56.10!white}\underline{5.75} & \cellcolor{heat5!23.57!white}5.05 & \cellcolor{heat6!9.14!white}0.83 & \cellcolor{heat7!73.58!white}4.92 & \cellcolor{heat8!100.00!white}\textbf{4.78} & \cellcolor{heat9!87.91!white}0.80 & \cellcolor{heat10!90.36!white}\underline{0.75} & \cellcolor{heat11!57.16!white}4.97 & \cellcolor{heat12!60.75!white}2.81 \\
LingBot-VLA~\cite{wu2026pragmatic} & \pretrainyes & \cellcolor{heatParam!70.49!white}4.20 & \cellcolor{heat1!89.77!white}6.71 & \cellcolor{heat2!76.73!white}\underline{4.28} & \cellcolor{heat3!28.37!white}5.33 & \cellcolor{heat4!17.85!white}1.83 & \cellcolor{heat5!59.51!white}10.89 & \cellcolor{heat6!57.82!white}5.25 & \cellcolor{heat7!52.83!white}3.82 & \cellcolor{heat8!48.59!white}2.78 & \cellcolor{heat9!79.12!white}0.72 & \cellcolor{heat10!80.72!white}0.67 & \cellcolor{heat11!64.83!white}5.50 & \cellcolor{heat12!64.50!white}2.96 \\
GalaxeaVLA (G0)~\cite{jiang2026galaxy} & \pretrainyes & \cellcolor{heatParam!78.02!white}3.24 & \cellcolor{heat1!58.81!white}4.53 & \cellcolor{heat2!50.36!white}2.83 & \cellcolor{heat3!44.48!white}8.10 & \cellcolor{heat4!37.37!white}3.83 & \cellcolor{heat5!70.03!white}12.60 & \cellcolor{heat6!61.45!white}5.58 & \cellcolor{heat7!40.57!white}3.17 & \cellcolor{heat8!25.71!white}1.89 & \cellcolor{heat9!76.92!white}0.70 & \cellcolor{heat10!80.72!white}0.67 & \cellcolor{heat11!69.46!white}5.82 & \cellcolor{heat12!64.50!white}2.96 \\
GigaWorld-Policy~\cite{ni2026gigaworld} & \pretrainyes & \cellcolor{heatParam!10.44!white}11.85 & \cellcolor{heat1!70.31!white}5.34 & \cellcolor{heat2!51.45!white}2.89 & \cellcolor{heat3!33.14!white}6.15 & \cellcolor{heat4!17.85!white}1.83 & \cellcolor{heat5!87.94!white}\underline{15.51} & \cellcolor{heat6!98.24!white}\underline{8.92} & \cellcolor{heat7!46.04!white}3.46 & \cellcolor{heat8!34.19!white}2.22 & \cellcolor{heat9!59.34!white}0.54 & \cellcolor{heat10!60.24!white}0.50 & \cellcolor{heat11!74.96!white}6.20 & \cellcolor{heat12!72.25!white}3.27 \\
StarVLA-$\alpha$~\cite{ye2026starvla} & \pretrainno & \cellcolor{heatParam!68.13!white}4.50 & \cellcolor{heat1!50.28!white}3.93 & \cellcolor{heat2!41.27!white}2.33 & \cellcolor{heat3!54.94!white}9.90 & \cellcolor{heat4!42.24!white}4.33 & \cellcolor{heat5!79.57!white}14.15 & \cellcolor{heat6!71.59!white}6.50 & \cellcolor{heat7!43.77!white}3.34 & \cellcolor{heat8!39.85!white}2.44 & \cellcolor{heat9!74.73!white}0.68 & \cellcolor{heat10!69.88!white}0.58 & \cellcolor{heat11!77.86!white}6.40 & \cellcolor{heat12!71.50!white}3.24 \\
Xiaomi-Robotics-0~\cite{cai2026xiaomi} & \pretrainyes & \cellcolor{heatParam!66.56!white}4.70 & \cellcolor{heat1!100.00!white}\textbf{7.43} & \cellcolor{heat2!100.00!white}\textbf{5.56} & \cellcolor{heat3!46.34!white}8.42 & \cellcolor{heat4!44.68!white}4.58 & \cellcolor{heat5!75.63!white}13.51 & \cellcolor{heat6!76.21!white}6.92 & \cellcolor{heat7!76.42!white}5.07 & \cellcolor{heat8!71.47!white}3.67 & \cellcolor{heat9!24.18!white}0.22 & \cellcolor{heat10!20.48!white}0.17 & \cellcolor{heat11!85.53!white}6.93 & \cellcolor{heat12!95.00!white}\underline{4.18} \\
X-WAM~\cite{xwam} & \pretrainyes & \cellcolor{heatParam!0.94!white}13.06 & \cellcolor{heat1!99.43!white}\underline{7.39} & \cellcolor{heat2!59.45!white}3.33 & \cellcolor{heat3!36.45!white}6.72 & \cellcolor{heat4!17.85!white}1.83 & \cellcolor{heat5!100.00!white}\textbf{17.47} & \cellcolor{heat6!100.00!white}\textbf{9.08} & \cellcolor{heat7!100.00!white}\textbf{6.32} & \cellcolor{heat8!97.17!white}\underline{4.67} & \cellcolor{heat9!62.64!white}0.57 & \cellcolor{heat10!30.12!white}0.25 & \cellcolor{heat11!96.53!white}\underline{7.69} & \cellcolor{heat12!86.25!white}3.83 \\
\midrule
\rowcolor{black!4}\textbf{BiWAM} & \pretrainno & \cellcolor{heatParam!100.00!white}\textbf{0.44} & \cellcolor{heat1!75.43!white}5.70 & \cellcolor{heat2!59.45!white}3.33 & \cellcolor{heat3!100.00!white}\textbf{17.65} & \cellcolor{heat4!100.00!white}\textbf{10.25} & \cellcolor{heat5!57.29!white}10.53 & \cellcolor{heat6!40.42!white}3.67 & \cellcolor{heat7!83.02!white}\underline{5.42} & \cellcolor{heat8!88.43!white}4.33 & \cellcolor{heat9!40.66!white}0.37 & \cellcolor{heat10!39.76!white}0.33 & \cellcolor{heat11!100.00!white}\textbf{7.93} & \cellcolor{heat12!100.00!white}\textbf{4.38} \\
\bottomrule
\end{tabular}
\par
\endgroup

  \smallskip
  \centering
  \includegraphics[page=6,width=.90\textwidth]{figures/all_figures.pdf}
  \caption{\textbf{RoboTwin 2.0.} Representative qualitative results in randomized scenes.}
  \label{fig:qual_robotwin}
\end{figure*}

\begin{figure*}[t]
  \begingroup
\centering
\captionof{table}{\textbf{LIBERO-Plus: zero-shot robustness.} Success rates (\%) across seven perturbation axes.}
\label{tab:libero-plus}
\small
\renewcommand{\arraystretch}{1.08}
\setlength{\aboverulesep}{1.5pt}
\setlength{\belowrulesep}{1.5pt}
\setlength{\tabcolsep}{2pt}
\begin{tabular}{@{}lcr*{8}{r}@{}}
\toprule
Method & Pretrain & Params (B) & Camera & Robot & Language & Light & Background & Noise & Layout & Average \\
\midrule
$\pi_0$~\cite{black2024pi_0} & \pretrainyes & \cellcolor{heatParam!74.93!white}\underline{3.30} & \cellcolor{heat1!38.47!white}13.80 & \cellcolor{heat2!0.00!white}6.00 & \cellcolor{heat3!61.43!white}58.80 & \cellcolor{heat4!100.00!white}\textbf{85.00} & \cellcolor{heat5!100.00!white}\textbf{81.40} & \cellcolor{heat6!100.00!white}\textbf{79.00} & \cellcolor{heat7!100.00!white}\textbf{68.90} & \cellcolor{heat8!90.79!white}\underline{53.60} \\
UniVLA~\cite{bu2025univla} & \pretrainyes & \cellcolor{heatParam!37.69!white}7.55 & \cellcolor{heat1!4.77!white}1.80 & \cellcolor{heat2!100.00!white}\textbf{46.20} & \cellcolor{heat3!100.00!white}\textbf{69.60} & \cellcolor{heat4!61.26!white}69.00 & \cellcolor{heat5!99.38!white}\underline{81.00} & \cellcolor{heat6!15.12!white}21.20 & \cellcolor{heat7!0.00!white}31.90 & \cellcolor{heat8!56.83!white}42.90 \\
WorldVLA~\cite{cen2025worldvla} & \pretrainno & \cellcolor{heatParam!42.16!white}7.04 & \cellcolor{heat1!0.00!white}0.10 & \cellcolor{heat2!54.48!white}27.90 & \cellcolor{heat3!0.00!white}41.60 & \cellcolor{heat4!0.00!white}43.70 & \cellcolor{heat5!0.00!white}17.10 & \cellcolor{heat6!0.00!white}10.90 & \cellcolor{heat7!16.49!white}38.00 & \cellcolor{heat8!0.00!white}25.00 \\
Fast-WAM~\cite{fastwam} & \pretrainno & \cellcolor{heatParam!0.00!white}11.85 & \cellcolor{heat1!45.77!white}\underline{16.40} & \cellcolor{heat2!95.77!white}\underline{44.50} & \cellcolor{heat3!97.50!white}\underline{68.90} & \cellcolor{heat4!83.54!white}78.20 & \cellcolor{heat5!56.92!white}53.70 & \cellcolor{heat6!39.35!white}37.70 & \cellcolor{heat7!77.84!white}\underline{60.70} & \cellcolor{heat8!84.13!white}51.50 \\
\midrule
\rowcolor{black!4}\textbf{BiWAM} & \pretrainno & \cellcolor{heatParam!100.00!white}\textbf{0.44} & \cellcolor{heat1!100.00!white}\textbf{35.71} & \cellcolor{heat2!58.41!white}29.48 & \cellcolor{heat3!37.32!white}52.05 & \cellcolor{heat4!89.69!white}\underline{80.74} & \cellcolor{heat5!97.42!white}79.74 & \cellcolor{heat6!89.30!white}\underline{71.71} & \cellcolor{heat7!75.24!white}59.74 & \cellcolor{heat8!100.00!white}\textbf{56.50} \\
\bottomrule
\end{tabular}
\par
\endgroup

  \smallskip
  \centering
  \includegraphics[page=8,width=.97\textwidth]{figures/all_figures.pdf}
  \caption{\textbf{LIBERO-Plus.} Representative qualitative results.}
  \label{fig:qual_libero_plus}
\end{figure*}

\FloatBarrier

\section{Real-world evaluation details}
\label{sec:supp_realworld}

\begin{samepage}
\paragraph{Hardware and tasks.}
As shown in \cref{fig:supp-realworld-hardware}, the platform consists of two AgileX PiPER-X arms, an elevated head camera, and a wrist camera on each arm.
For parcel sorting, the robot moves soft and rigid parcels from left to right with their labels facing up, turning face-down parcels as needed.
For the box-and-toy task, it shapes a cardboard box, places a toy inside, and folds the flaps.

\end{samepage}

\paragraph{Evaluation protocol.}
For each parcel type, BiWAM is evaluated on 80 trials: 40 ID and 40 OOD, with OOD parcels unseen during training.
For box-and-toy, ID boxes have one corrugated layer and OOD boxes have 1.5 layers.
\cref{tab:realworld} in the main paper summarizes the box-and-toy results.

\begin{strip}
  \centering
  \includegraphics[page=20,width=\textwidth,trim=0 14 0 3,clip]{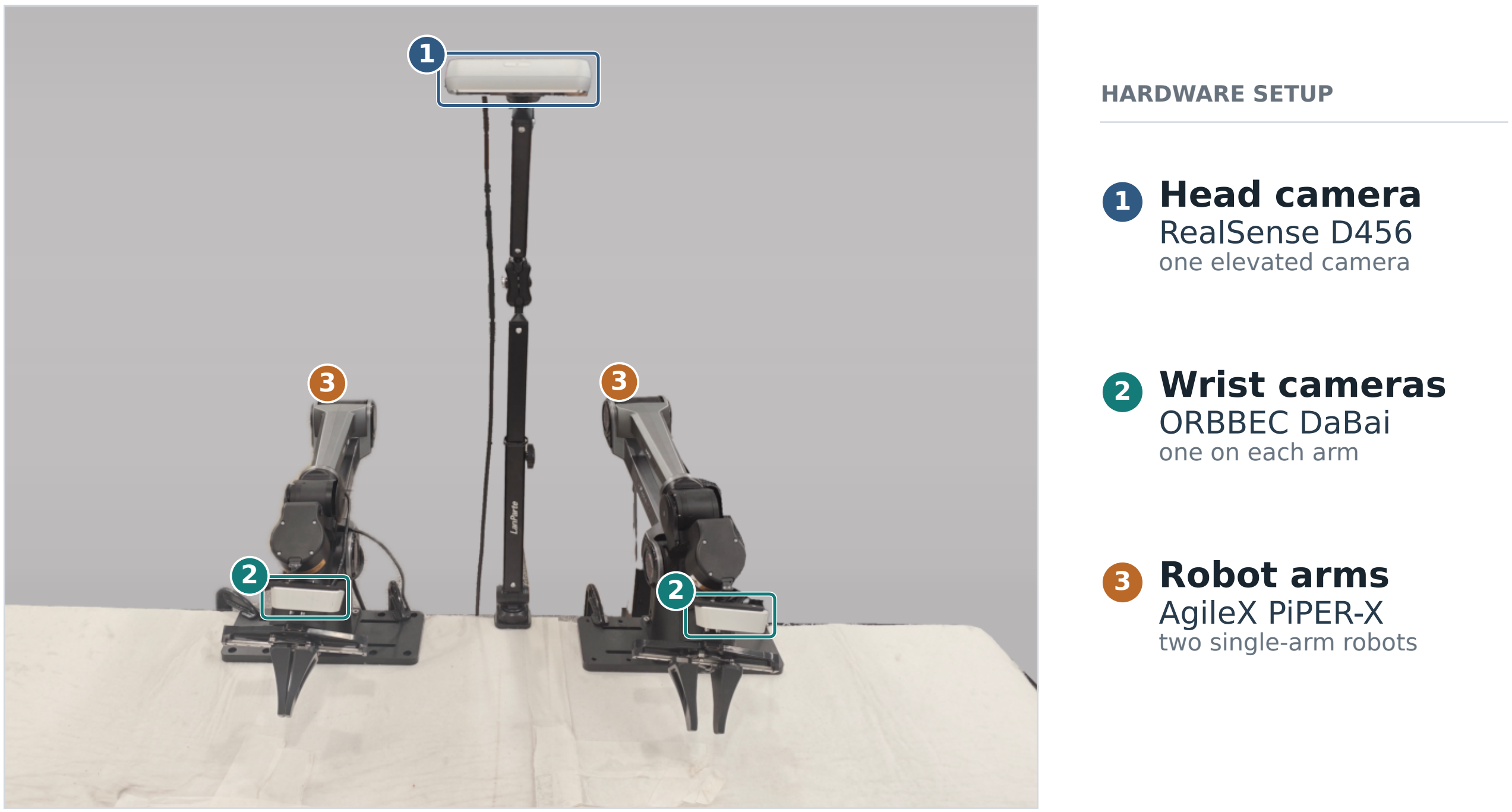}
  \captionof{figure}{\textbf{Real-world hardware setup.} The setup consists of two AgileX PiPER-X single-arm robots, each equipped with an ORBBEC DaBai wrist camera, and one elevated RealSense D456 head camera.}
  \label{fig:supp-realworld-hardware}
\end{strip}

\subsection{Real-world execution examples}

\begin{figure*}[t]
  \centering
  \includegraphics[page=12,width=.93\textwidth]{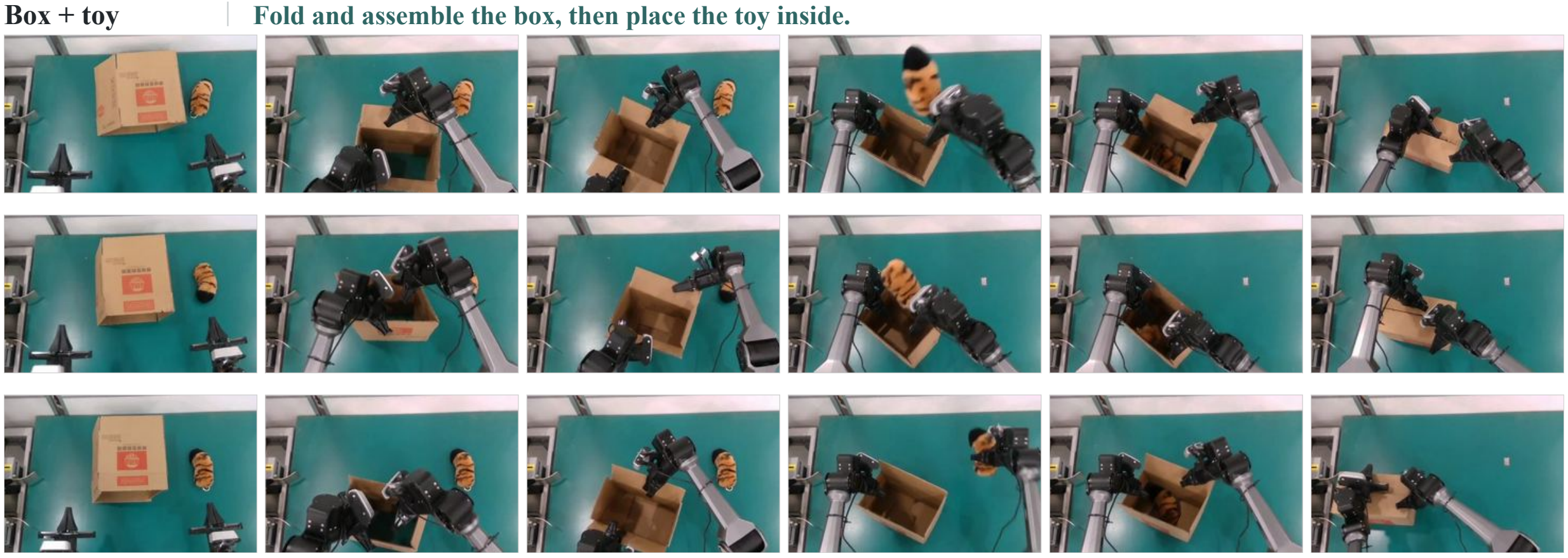}
  \caption{\textbf{Additional box-and-toy examples.} Rows show six selected head-camera observations per execution.}
  \label{fig:realworld_box_supp}
\end{figure*}

\cref{fig:realworld_soft_supp,fig:realworld_rigid_supp,fig:realworld_box_supp} show additional head-camera observations of parcel sorting and the box-and-toy task.

\begin{figure*}[t]
  \centering
  \includegraphics[page=10,width=\textwidth]{figures/all_figures.pdf}
  \caption{\textbf{Additional soft-parcel examples.} Rows show six head-camera observations of front- and back-facing parcels.}
  \label{fig:realworld_soft_supp}
\end{figure*}

\begin{figure*}[t]
  \centering
  \includegraphics[page=11,width=\textwidth]{figures/all_figures.pdf}
  \caption{\textbf{Additional rigid-parcel examples.} Rows show six head-camera observations of front- and back-facing parcels.}
  \label{fig:realworld_rigid_supp}
\end{figure*}

\FloatBarrier
\clearpage
\raggedbottom
\section{Attention analysis}
\label{sec:supp_attention}

\paragraph{Setup.}
We visualize attention on two RoboTwin demonstration frames, can transfer and food placement.
Expert attention is taken from the last of four flow evaluations ($u=0.25$).
The visual maps overlay attention on the current observation for all action and consequence positions.

\paragraph{Arm-associated states.}
The main-paper visualizations show that the two arms attend differently to the shared scene: wrist-view responses highlight manipulated objects, while head-view responses emphasize the corresponding arm regions.
These maps average ArmPool's second-layer cross-attention over 16 heads and four queries per arm; the head-view boxes show workspaces constructed from demonstration trajectories.

\begin{figure*}[p]
  \centering
  \includegraphics[page=19,width=\textwidth]{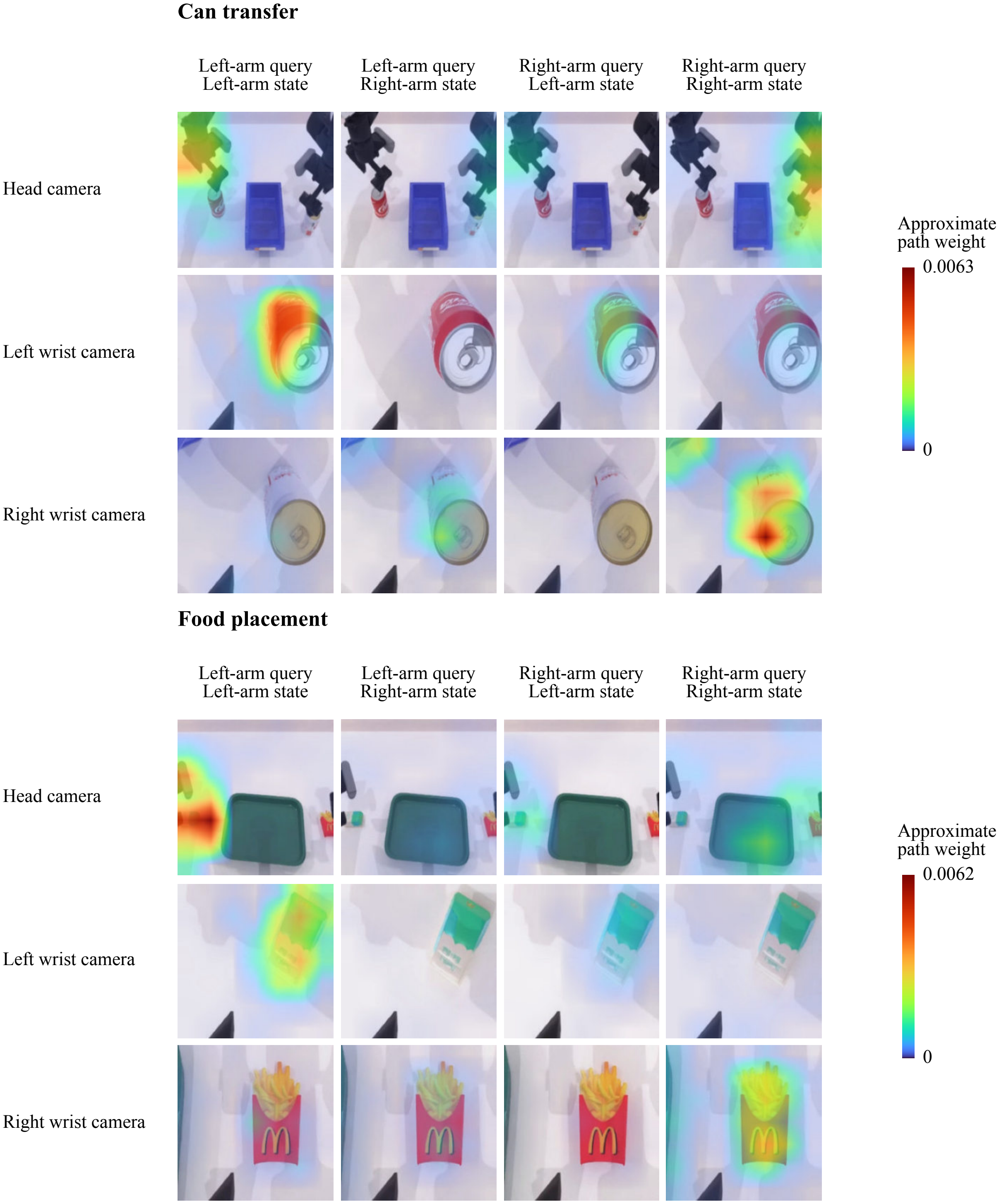}
  \caption{\textbf{Consequence-query paths through arm states.} The $c_{20}$ paths are separated by query arm and state arm across camera views.}
  \label{fig:attention-b-split}
\end{figure*}

\begin{figure*}[p]
  \centering
  \includegraphics[page=16,width=\textwidth]{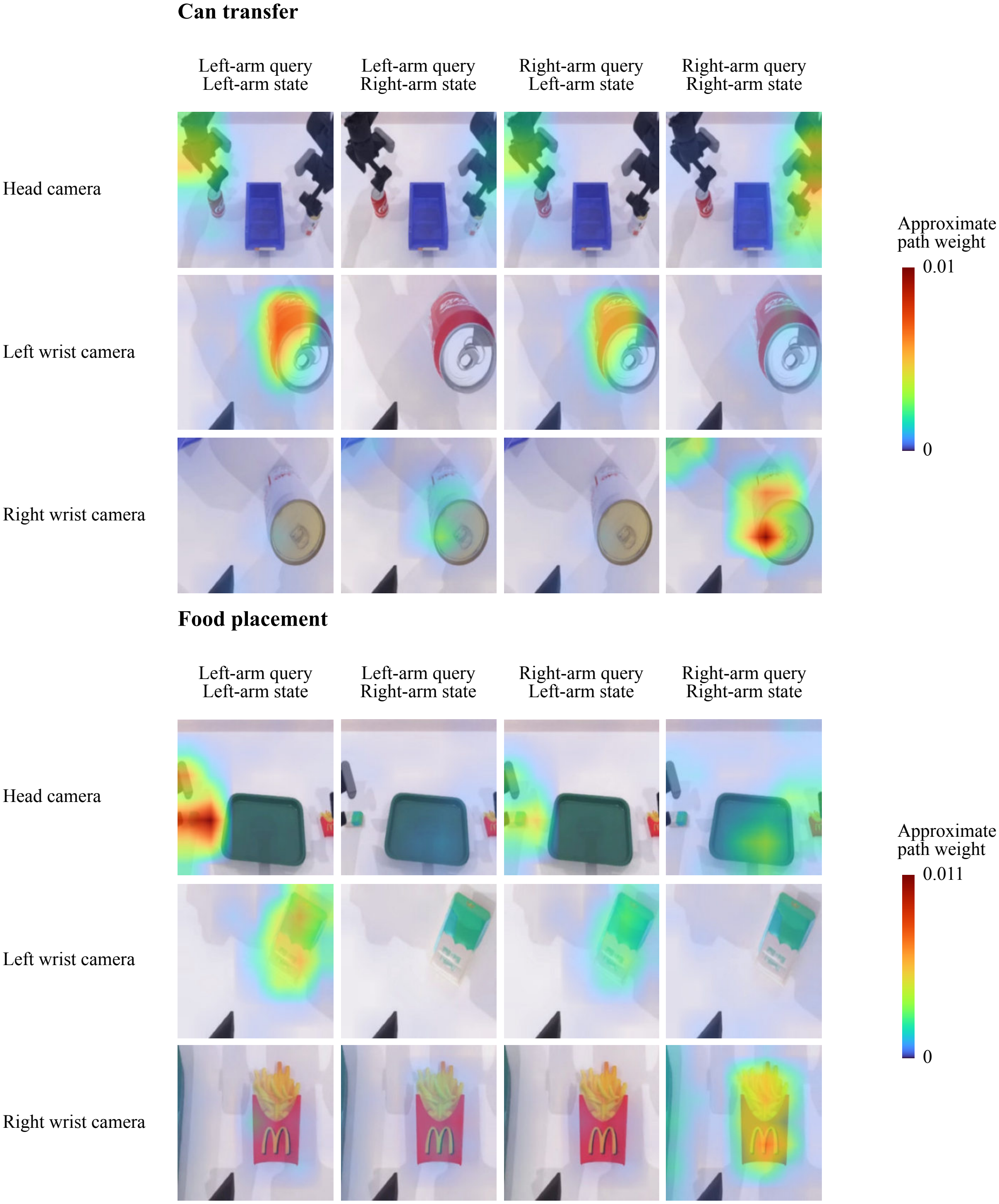}
  \caption{\textbf{Action-query paths through arm states.} The $a_{19}$ paths are separated by query arm and state arm across camera views.}
  \label{fig:attention-c-split}
\end{figure*}

\paragraph{Paths through arm states.}
We extend this analysis to the visual context available to action and consequence queries through the arm states.
For query $q$, let $S_{qk}$ denote expert layer-1 self-attention to state token $k$, and $P_{kp}$ the ArmPool layer-2 cross-attention from that state to image-indexed context token $p$, each averaged over 16 heads.
We summarize the approximate path through the eight state tokens as
\begin{equation}
  \widehat{H}_{q}(p)=\sum_{k=1}^{8} S_{qk}P_{kp}.
  \label{eq:supp_attention_path}
\end{equation}
This product describes an attention path rather than full output-to-pixel attribution.
In \cref{fig:attention-b-split,fig:attention-c-split}, the paths through the left and right states highlight different arm regions in the head view and their corresponding wrist views. For example, in can transfer, the left-state paths emphasize the red can in the left wrist view, while the right-state paths emphasize the can in the right wrist view.
Both query arms show paths through each state, although their strengths differ. These patterns are consistent with access to both arm-associated representations in the shared expert.

\begin{figure*}[p]
  \centering
  \includegraphics[page=18,width=\textwidth]{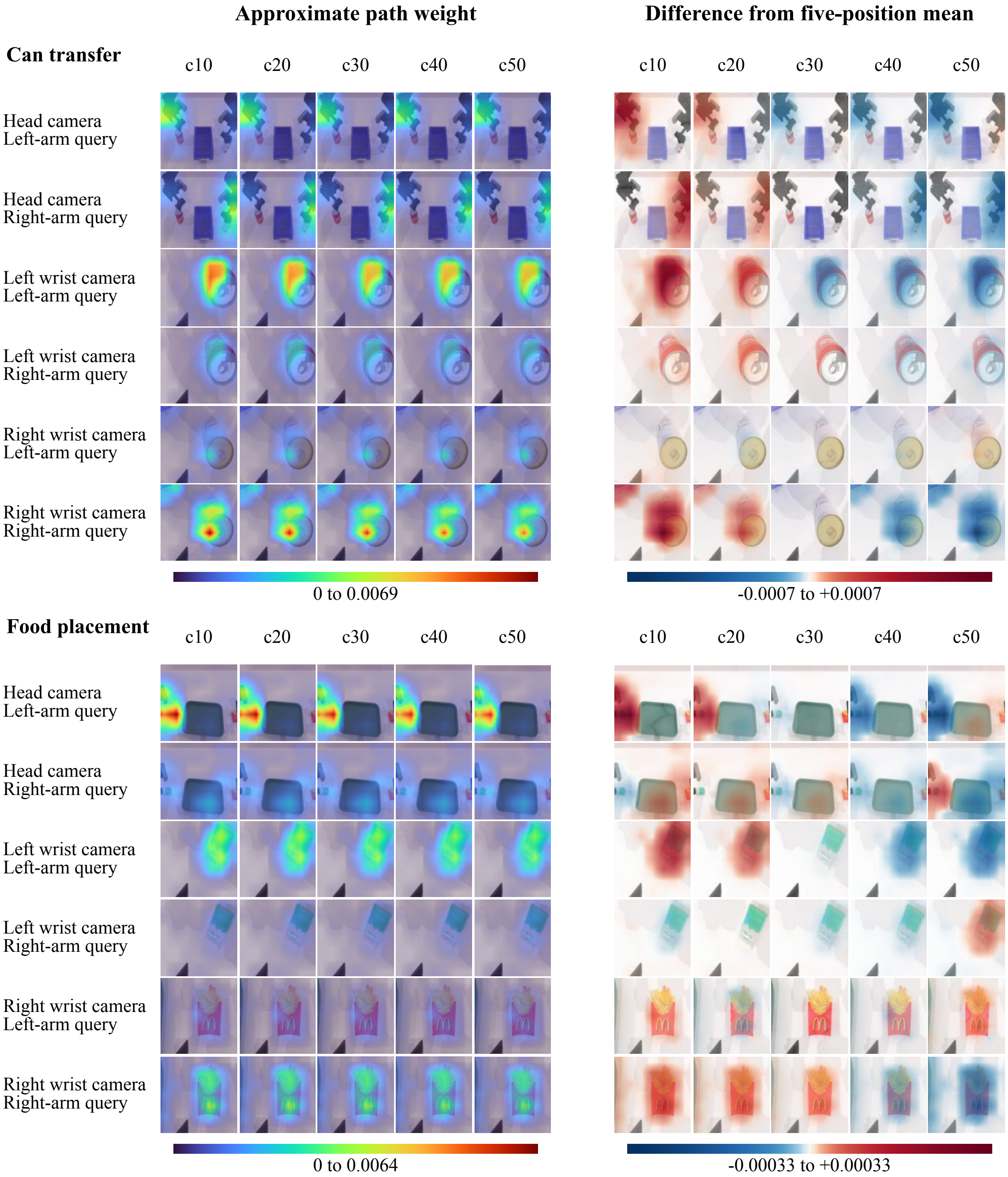}
  \caption{\textbf{Consequence-query paths across positions.} Path weights and deviations from their five-position mean for $c_{10}$--$c_{50}$.}
  \label{fig:attention-b-positions}
\end{figure*}

\begin{figure*}[p]
  \centering
  \includegraphics[page=15,width=\textwidth]{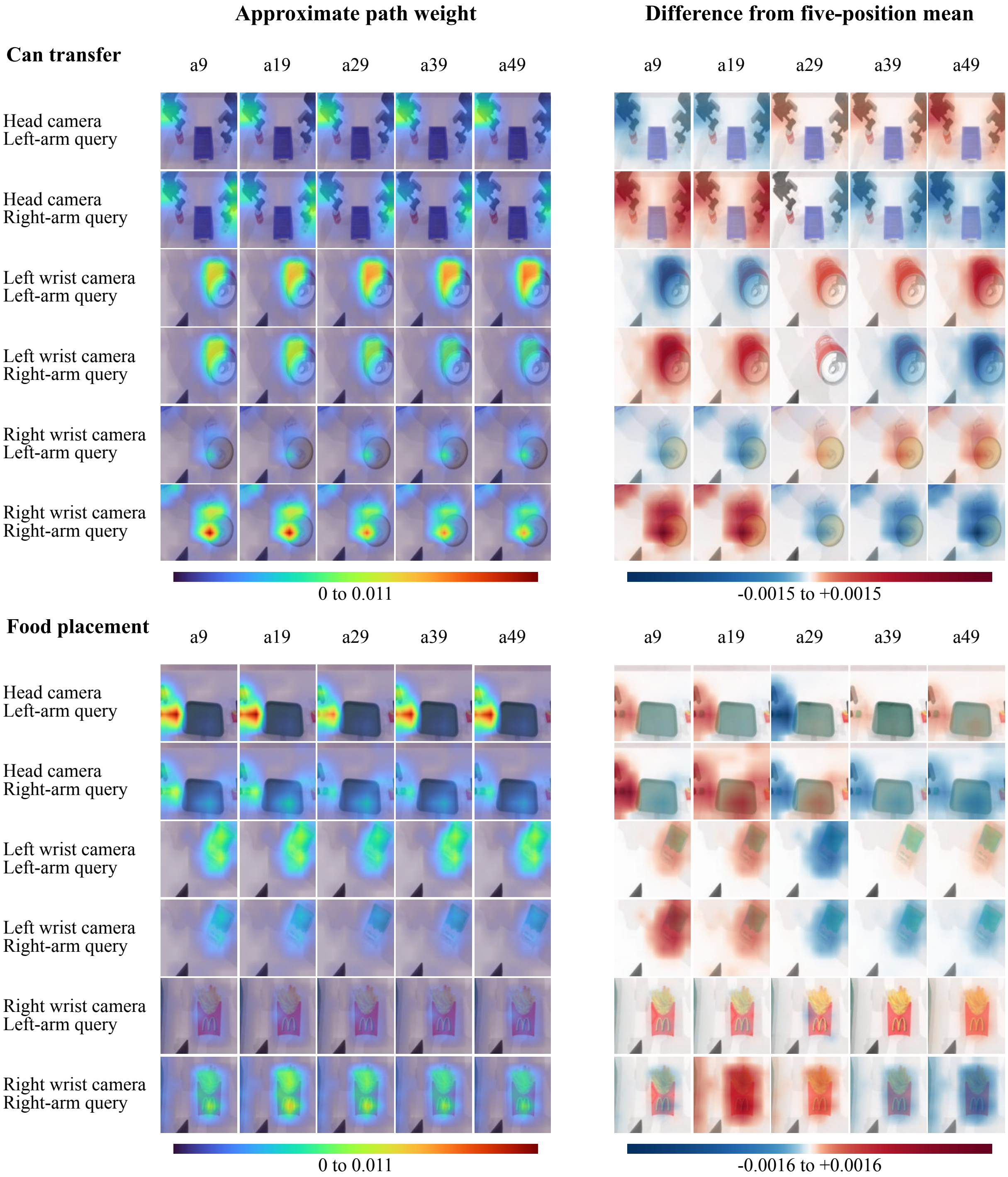}
  \caption{\textbf{Action-query paths across positions.} Path weights and deviations from their five-position mean for $a_{9}$--$a_{49}$.}
  \label{fig:attention-c-positions}
\end{figure*}

\paragraph{Attention across positions.}
\cref{fig:attention-b-positions,fig:attention-c-positions} show the paths for multiple consequence and action positions.
For each camera and query arm, the difference maps subtract the mean over the five displayed positions; red and blue indicate values above and below that mean.
Across positions, the absolute maps retain similar spatial patterns, while the difference maps reveal changes in relative path weights. For example, in can transfer, the left action query's path to the left wrist view is below its five-position mean at a9 and a19 and above it at later positions. These maps describe changes in attention to the same observation, rather than predicted future images.

\begin{figure*}[p]
  \centering
  \includegraphics[page=17,width=\textwidth]{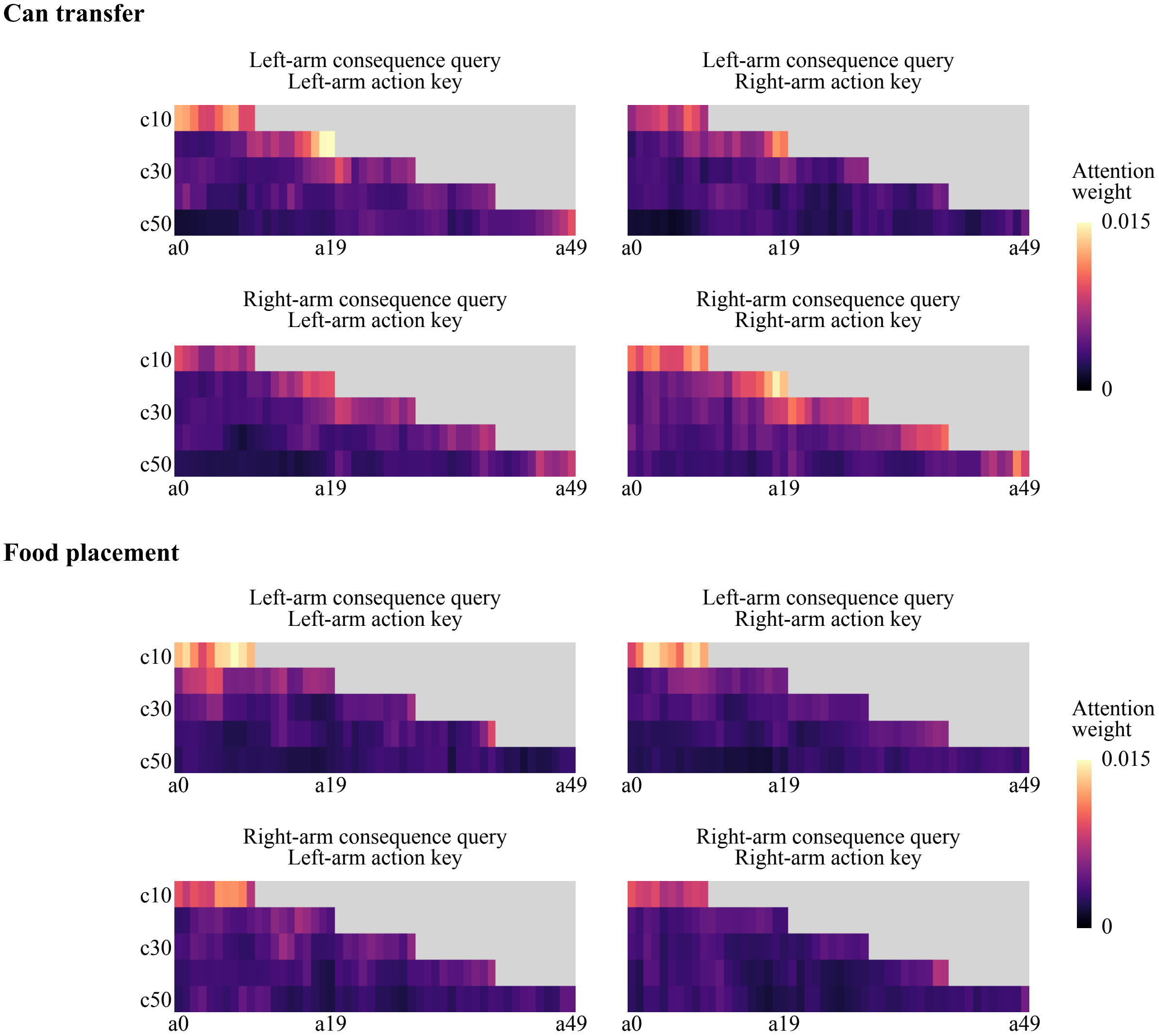}
  \caption{\textbf{Consequence-to-action attention.} Each matrix shows a query-arm/key-arm pair; gray cells are masked.}
  \label{fig:attention-b-matrix}
\end{figure*}

\begin{figure*}[p]
  \centering
  \includegraphics[page=14,width=\textwidth]{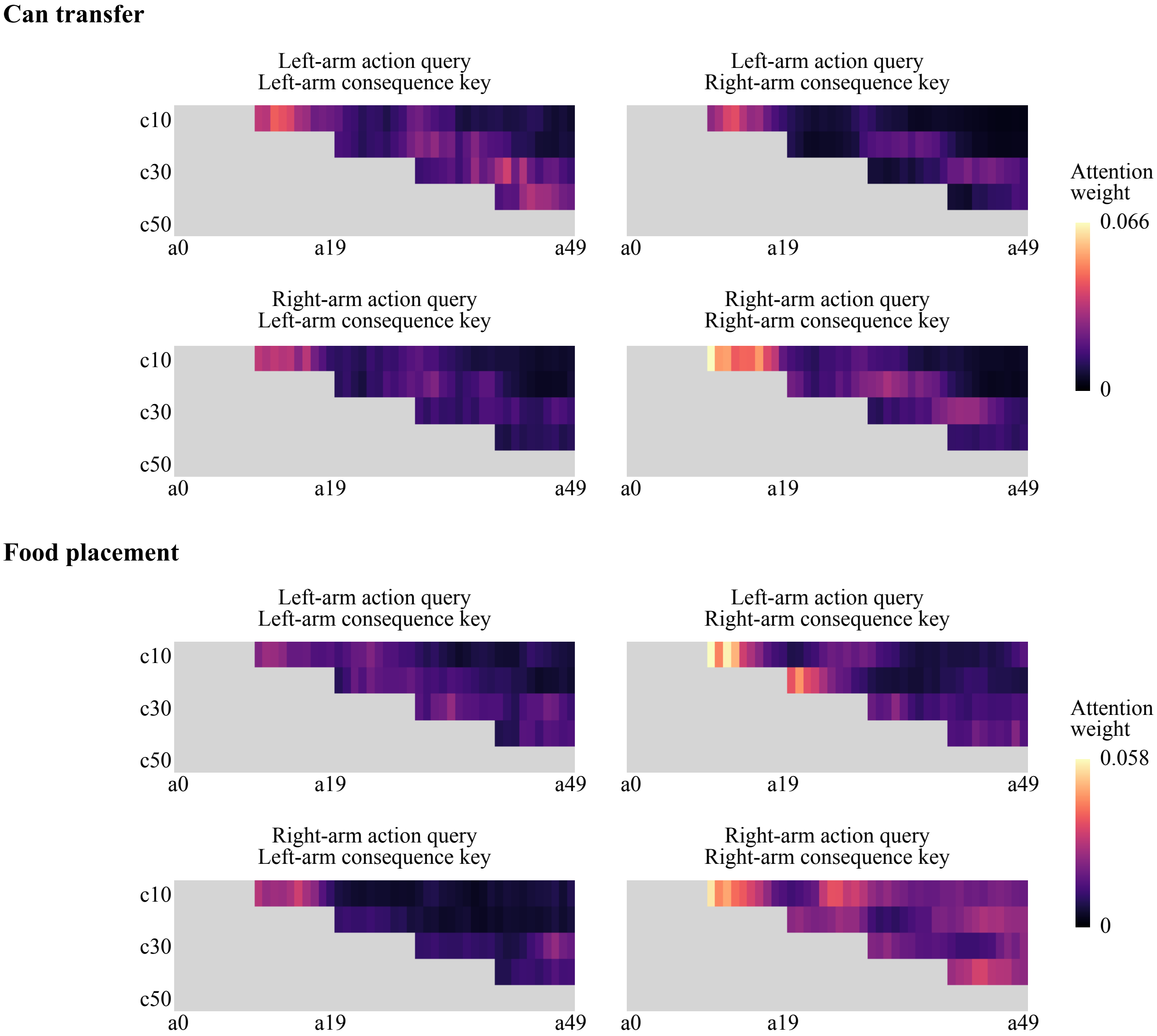}
  \caption{\textbf{Action-to-consequence attention.} The transposed matrices show action queries horizontally and consequence keys vertically; gray cells are masked.}
  \label{fig:attention-c-matrix}
\end{figure*}

\paragraph{Action--consequence interaction.}
\cref{fig:attention-b-matrix,fig:attention-c-matrix} show expert layer-12 attention in the two directions, averaged over 16 heads.
Gray cells mark the fixed causal mask; within the visible region, attention varies across tasks, positions, and arm pairs. For example, in food placement, $c_{10}$ assigns comparatively high attention to early action positions, while action queries after position 10 attend to $c_{10}$.
These patterns show attention allocation along the proposed interface; the visibility boundary itself is specified by the mask.

\FloatBarrier

\end{document}